\documentclass[11pt]{article}

\PassOptionsToPackage{hyphens}{url}
\usepackage[final]{acl}

\usepackage{times}
\usepackage{latexsym}

\usepackage[T1]{fontenc}

\usepackage[utf8]{inputenc}

\usepackage{microtype}

\usepackage{inconsolata}

\usepackage{graphicx}

\newcommand{\minisection}[1]{\vspace{0.0in} \noindent {\bf #1}}
\usepackage{caption}
\usepackage{array}
\newcolumntype{C}[1]{>{\centering\arraybackslash}p{#1}}
\usepackage{graphicx}
\usepackage{multirow}
\usepackage{subcaption}
\usepackage{booktabs}
\usepackage{pifont}
\usepackage{fancyvrb} 
\usepackage{adjustbox}
\usepackage{array}
\usepackage{amssymb}
\usepackage[most]{tcolorbox}
\usepackage{listings}
\usepackage{xcolor}
\usepackage{colortbl}
\usepackage{pifont}
\usepackage{enumitem}
\usepackage{makecell}
\usepackage{bbm}
\usepackage{bm}

\newcommand\tbu[1]{\textcolor{black}{#1}}
\newcommand\jh[1]{\textcolor{black}{#1}}
\newcommand\cv[1]{\textcolor{black}{#1}}
\newcommand\ec[1]{\textcolor{black}{#1}}
\newcommand\cam[1]{\textcolor{black}{#1}}

\title{Progress-Aware Action Generation and Selection for Web Agents}

\author{
  Joonhyun Jeong\textsuperscript{1,2},
  Gilhyun Nam\textsuperscript{2},
  Yeonsung Jung\textsuperscript{2},
  Eunho Yang\textsuperscript{2,3}\thanks{Corresponding author.}
\\
  \textsuperscript{1}NAVER Cloud \quad
  \textsuperscript{2}KAIST \quad
  \textsuperscript{3}AITRICS
\\
  \texttt{joonhyun.jeong@navercorp.com} \quad
  \texttt{\{gilhyun.nam, ys.jung, eunhoy\}@kaist.ac.kr}
}

\begin{document}
\maketitle
\begin{abstract}
Despite recent advances in large language models, state-of-the-art web agents still suffer from high failure rates and lag behind human performance in diverse web environments.
We attribute this limitation to greedy reasoning without explicit awareness of task progress, i.e., which essential steps have been completed and which remain.
This often leads agents to skip key steps or produce incoherent and oscillatory trajectories.
To address this, we propose MAPLE, a simple yet effective add-on method with \textbf{M}et\textbf{A}-\textbf{PL}an guided action generation and s\textbf{E}lection.
MAPLE enables web agents to track progress and select actions aligned with the remaining subtasks.
Experiments across diverse web benchmarks show that MAPLE substantially outperforms previous state-of-the-art web agent frameworks by mitigating common failures caused by the lack of progress awareness. Code is available at \url{https://github.com/naver-ai/MAPLE}.

\end{abstract}

\section{Introduction}
\label{sec:intro}

Recent advancements in Large Language Models (LLMs) have enabled strong reasoning and planning capabilities across complex language tasks~\cite{wei2022chain, wang2022self, liu2024deepseek} and agentic applications~\cite{yao2023react, shinn2023reflexion, rap}.
However, web agents still struggle to generalize to complex GUI environments~\cite{zhou2023webarena, koh2024visualwebarena, deng2023mind2web}, where long-horizon tasks require coherent interactions with many web elements such as buttons, input fields, and visual content.
To address this, recent frameworks~\cite{treesearch, webdreamer} have explored adaptive planning strategies, such as backtracking or simulation-based action evaluation.

\begin{figure*}[t]
    \centering
    \includegraphics[width=1.0\textwidth]{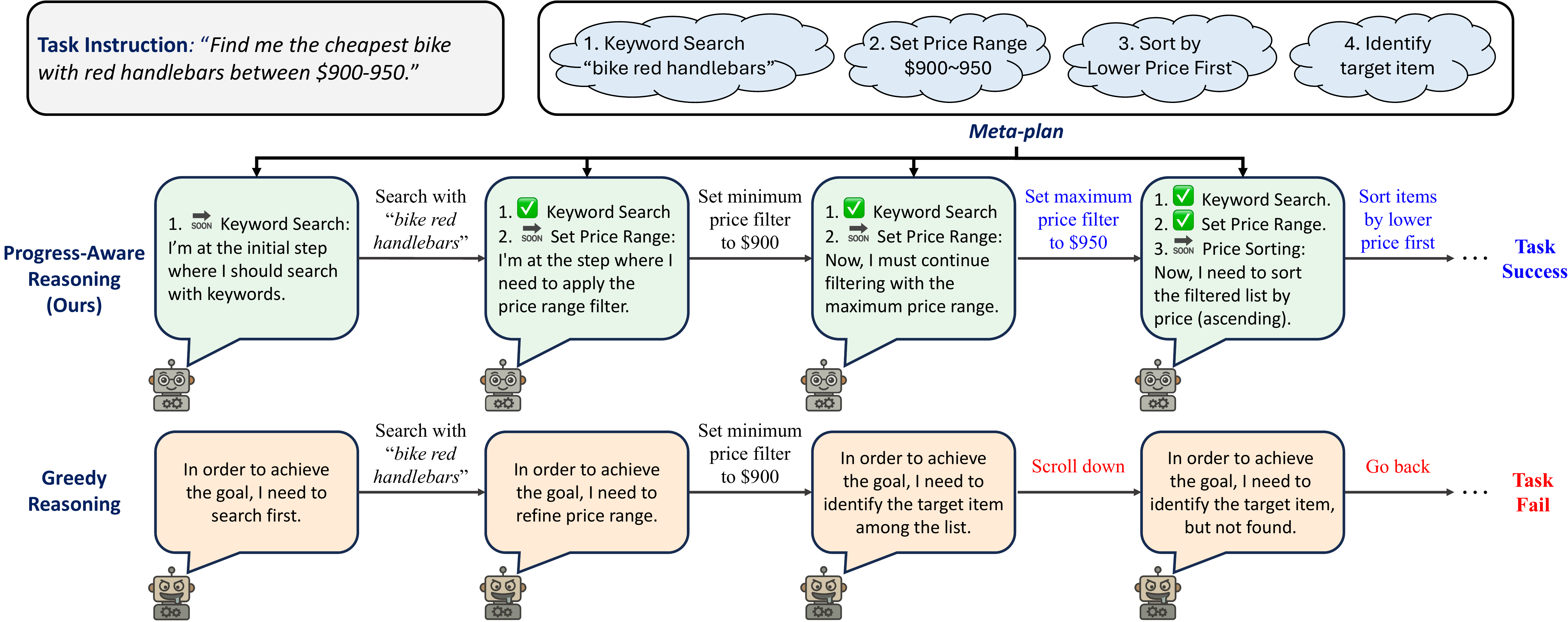}
    \vspace{-5mm}
    \caption{\jh{Agent trajectories under different reasoning approaches. Upper flow: progress-aware reasoning approach (ours). Lower flow: greedy reasoning~\cite{webdreamer, treesearch}. Progress-aware reasoning via meta-plan enables agent to successfully complete task by maintaining a coherent trajectory, without skipping essential steps.}}
\label{fig:teaser_trajectory}
\vspace{-4mm}
\end{figure*}

Despite these advances, existing web agents~\cite{treesearch, webdreamer} still often exhibit greedy reasoning: they predict the next action without explicitly tracking which key steps have been completed and which remain.
This lack of progress awareness leads to suboptimal behaviors, such as skipping essential steps, producing incoherent trajectories, or repeating invalid actions.
As shown in Figure~\ref{fig:teaser_trajectory}, a greedy agent may scroll down instead of completing the price filtering process, and further skip the sorting step required to find the cheapest item.

To address these limitations, we propose MAPLE, a simple yet effective add-on method with \textbf{M}et\textbf{A}-\textbf{PL}an guided action generation and s\textbf{E}lection.
First, MAPLE decomposes the task instruction into high-level subtasks, and then uses this meta-plan to guide the agent to reason about its current progress for generating next action candidates.
Among these on-track action candidates, however, distinguishing the most goal-directed action can still be challenging.
Existing value functions~\cite{webdreamer, treesearch} often assign the same scores to such on-track candidates, failing to distinguish goal-directed actions from less effective detours.
To address this ambiguity, we propose progress-aware voting that selects the action most aligned with the next remaining subtask within the meta-plan, steering the agent toward more effective trajectories.
Consequently, MAPLE enables more coherent, effective navigation while mitigating common failures such as skipping essential steps, oscillatory trajectories, premature termination, and invalid action repetition.

Experiments on diverse GUI benchmarks~\cite{koh2024visualwebarena, aitw, zhou2023webarena} demonstrate that MAPLE achieves superior task success rates compared to previous state-of-the-art web agent frameworks~\cite{webdreamer, treesearch, erdogan2025plan}.
In summary, our contributions are threefold:
\vspace{-2mm}
\begin{itemize}[noitemsep, topsep=6pt]
    \item We identify key failure modes of existing web agents, showing that greedy reasoning without progress awareness leads to suboptimal trajectories.
    \item We propose MAPLE, a meta-plan-guided action generation and selection method that enables web agents to track progress and take more goal-directed actions.
    \item Extensive experiments show that MAPLE outperforms state-of-the-art frameworks and further improves them as a plug-and-play add-on.
\end{itemize}

\section{Related Work}
\label{sec:related_work}
\subsection{Web Agents}
With the advancements in LLM reasoning~\cite{wei2022chain, zhou2022least}, early web agents~\cite{gur2023real, yao2023react, deng2023mind2web} employed LLMs as controllers to automate web tasks through sequential interactions with web environments~\cite{deng2023mind2web, zhou2023webarena, koh2024visualwebarena}.
To improve efficiency over processing lengthy HTML inputs, recent works~\cite{cheng2024seeclick, zheng2024seeact, lin2025showui} leverage visual patch tokens from screenshots with multimodal LLMs~\cite{achiam2023gpt4, wang2024qwen2}.
Another line of work~\cite{webdreamer, treesearch} improves planning by incorporating adaptive planning strategies such as action simulation or backtracking.
However, these frameworks still struggle on long-horizon tasks \cv{(Figure~\ref{fig:difficulty_level})} that require tracking task progress, including which steps have been completed and which remain.
We address \cam{this} by equipping web agents with progress-aware action generation and selection, enabling more \cam{coherent} navigation.

\subsection{Agents Guided by Meta-Plan}
Meta-plan guided reasoning has been widely explored for complex and long-horizon tasks, from decomposing language reasoning problems into simpler subtasks~\cite{khot2022decomposed, zheng2023take, wang2023plan} to coordinating diverse agentic tools~\cite{ruan2023tptu, shen2023hugginggpt, sun2023adaplanner, lin2023swiftsage, kim2024llmcompiler}.
More closely related to ours, \cam{recent web agent frameworks~\cite{gao2023assistgui,zhang2408webpilot,liu2502pcagent, erdogan2025plan, xiong2025mpo, cheng2025webatlas, wang-etal-2026-webxskill}} explicitly use meta-plans to guide action generation during web navigation.
Despite the advances, these frameworks may still suffer from potential plan-to-action grounding errors that may arise when the high-level meta-plan is incorrectly decoded into \cam{low-level actions}, as abstract concepts within the meta-plan are often misinterpreted by the policy model.
\cam{To mitigate such errors, we generate multiple candidate actions from the policy model and select the most promising one based on its alignment with the next intended step in the meta-plan.}
\cam{While Web-Shepherd~\cite{chae2026webshepherd} also performs this progress-aware action selection with a process reward model~\cite{lightman2024let} trained solely on web tasks, our progress-aware action selection is training-free and hence readily applicable to other GUI domains such as mobile environments~\cite{aitw}.}
\begin{figure*}
    \vspace{-0.5mm}
    \centering
    \includegraphics[width=1.0\textwidth]{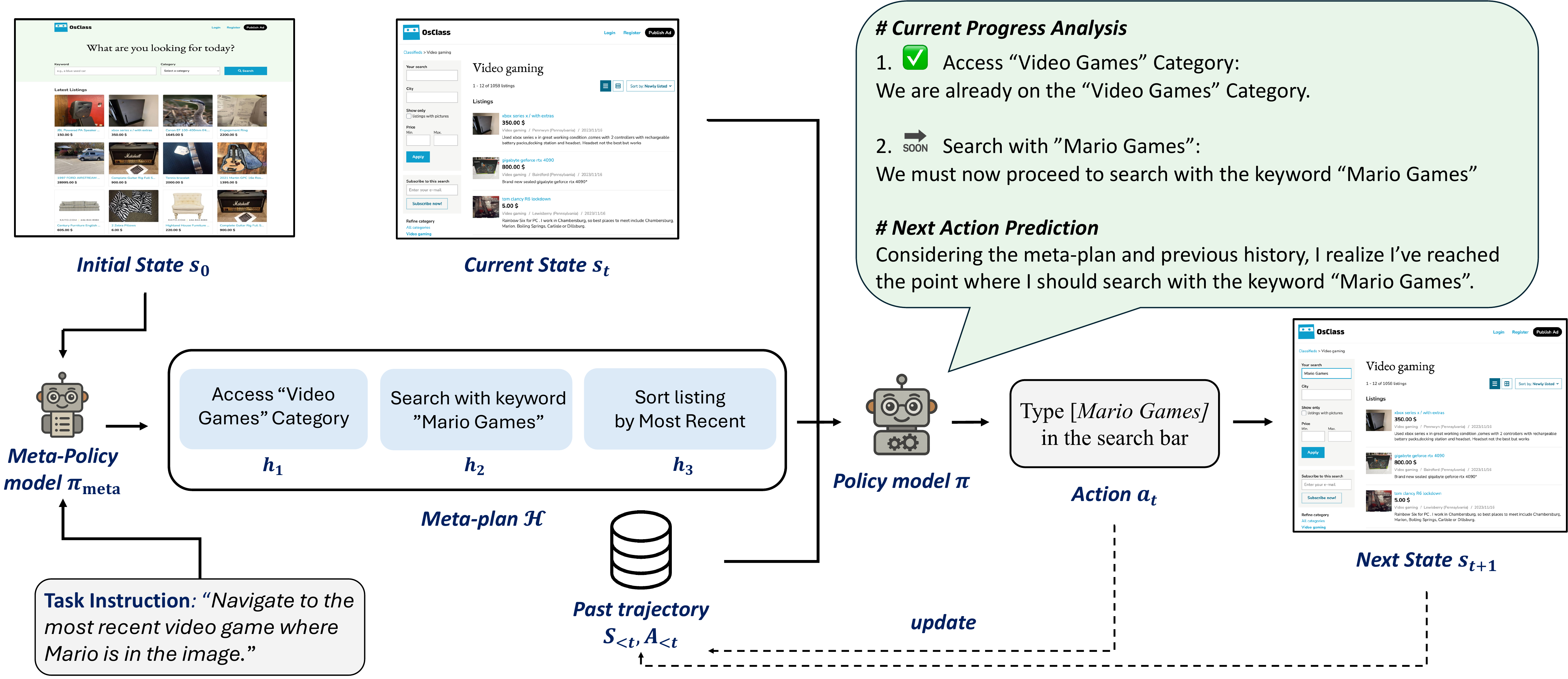}
    \caption{Overview of action generation governed by the meta-plan. Based on progress-aware reasoning, the policy model generates a coherent action aligned with upcoming steps in the meta-plan.}
\label{fig:action_gen}
\vspace{-5.5mm}
\end{figure*}
\section{Method}
\label{sec:method}

In this section, we first describe problem formulation of existing web agents~(Sec.~\ref{sec:method_2_1_preliminary}) and then introduce MAPLE, a general add-on method designed to enhance the web agents via progress-aware action generation (Sec.~\ref{sec:method_2_2_action_generation}) and \jh{selection}~(Sec.~\ref{sec:method_2_3_action_evaluation}).

 \subsection{Preliminary}
 \label{sec:method_2_1_preliminary}

In the standard web agent framework, an agent aims to complete a given instruction $I$ (e.g., “\textit{Find me the cheapest bike with \jh{red} handlebars between \$900-950}”) through sequential interactions \ec{with the web} environment. At each time step $t$, given the current observation $s_t$ including a web HTML document and the corresponding screenshot image, the agent predicts the next action $a_t$ (e.g., “\textit{type `bike' in the search bar}”) via a policy model $\pi$ \jh{powered} by a multimodal LLM:
\vspace{-2mm}
\begin{equation}
a_t = \pi(s_t, I).
\label{eq:1_policy}
\end{equation}
Under the Markov Decision Process (MDP), the policy $\pi$ aims to generate an \textit{on-track} action that transitions to the desired next state $s_{t+1}$, which possibly steers the agent toward the final state $s_{\hat{t}}$ that satisfies the objective $I$:
\vspace{-1mm}
\begin{equation}
\begin{aligned}
s_{t+1} &= \mathcal{S}(s_t, a_t), \text{where}\ \exists\, \ \hat{t} \geq t+1 \\
&\mathrm{ s.t. } \  R(s_{\hat{t}} \mid I) = 1.
\end{aligned}
\label{eq:2_mdp}
\vspace{-1mm}
\end{equation}
\jh{Here,} $\mathcal{S}$ denotes \ec{state} transition function and $R(\cdot)$ is a binary indicator of whether the final state $s_{\hat{t}}$ fulfills the given objective $I$ or not. However, existing frameworks~\cite{webdreamer, treesearch} often fall into a suboptimal state $s^{*}_{t+1}$ due to the greedy reasoning process of $\pi$.
Specifically, for each time step $t$, the policy model $\pi$ only reasons about the immediate next plan \cv{for achieving the goal under the current state $s_t$}, \jh{predicting} actions without adequately reflecting on what has been achieved so far and what remains in the task (\tbu{Figure}~\ref{fig:teaser_trajectory}).

\begin{figure*}[t]
    \centering
    \includegraphics[width=1.0\textwidth]{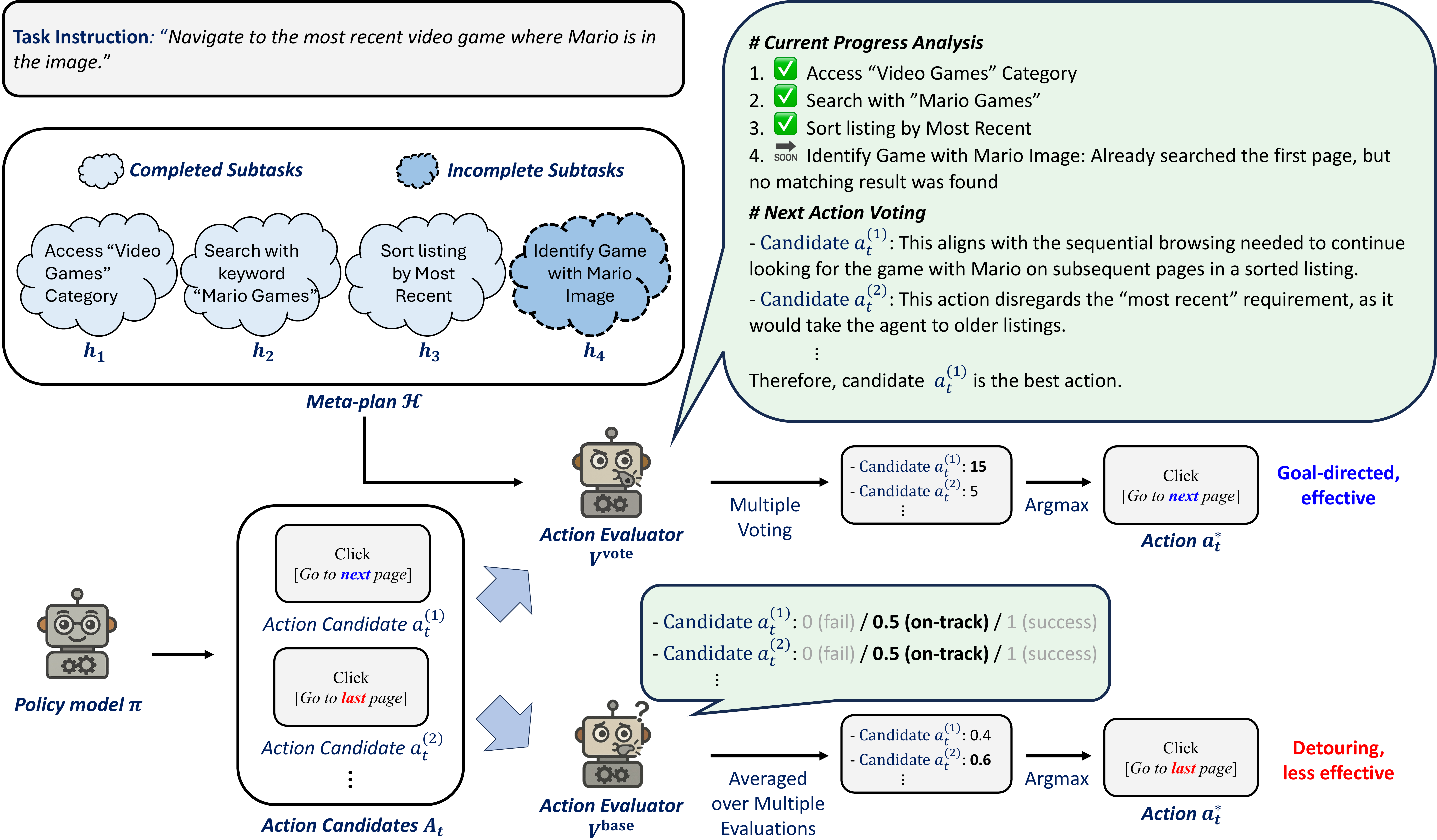}
    \vspace{-6mm}
    \caption{Overview of action \jh{selection} governed by the meta-plan. Without guidance from the meta-plan (bottom), the conventional evaluator may indiscriminately select an on-track yet detouring action (e.g., backward search despite the \jh{listings} already being sorted by most recent first). In contrast, our evaluator (top), guided by progress-aware reasoning,  explicitly votes for the effective on-track action (e.g., forward search) aligned with the next remaining subgoal in the meta-plan, thereby steering the agent onto a \ec{more} goal-directed trajectory.}
     %
\label{fig:action_eval}
\vspace{-5mm}
\end{figure*}
\subsection{Action \jh{Candidate} Generation with Meta-Plan}
 \label{sec:method_2_2_action_generation}

To promote more coherent and goal-aligned behavior, we explicitly ground the policy model $\pi$ on a meta-plan $\mathcal{H} = (h_1, h_2, \dots, h_K)$, where each $h_k$ denotes a high-level subtask that must be completed in sequence to fulfill the objective $I$, as illustrated in Figure~\ref{fig:action_gen}:
\vspace{-1mm}
\begin{equation}
\mathcal{H} = \pi_{\text{meta}}(I, s_0).
\label{eq:3_meta_policy_gen}
\end{equation}
\jh{Here}, $\pi_{\text{meta}}$ denotes a meta-policy model which decomposes objective $I$ into a sequence of high-level subtask plans $h_k$ starting from initial state $s_0$. In practice, we employ an off-the-shelf multimodal LLM~\cite{gpt4o} as the meta-policy model to generate \cv{$K$ subtasks}.
This meta-plan serves as a guide for the agent to keep track of its own progress and instills a structured vision of remaining subgoals.
\cam{By default, we keep the meta-plan fixed throughout the trajectory as a consistent reference for progress tracking.
We discuss the effect of updating the meta-plan mid-trajectory in Appendix~\ref{appendix:dynamic_replanning}.}

\jh{To ground the agent's next action based on current progress within the meta-plan}, we revise Eq.~\ref{eq:1_policy} for the policy model $\pi$ to be conditioned additionally on \cv{the meta-plan $\mathcal{H}$ and the trajectory \ec{history} $\bm{S}_{<t} = (s_0, \ldots, s_{t-1}), \bm{A}_{<t} = (a_0, \ldots, a_{t-1})$}:
\begin{equation}
a_t = \pi(s_t, I \mid \mathcal{H}, \bm{S}_{<t}, \bm{A}_{<t}).
\label{eq:4_action_gen_meta_policy}
\end{equation}
\cv{Under this reformulation, the policy model $\pi$ predicts the next action that can achieve the remaining incomplete subtask in the meta-plan, by reasoning current progress on the meta-plan based on the current trajectory.}
\cv{Within Eq.~\ref{eq:4_action_gen_meta_policy}, the policy model $\pi$ internally reasons current progress at each time step $t$ by judging completion status $c_k \in \{0, 1\}$ for each subtask $h_k$ in the meta-plan $\mathcal{H}$, resulting in a progress vector $\bm{c}_{t} = [c_1, c_2, \dots, c_K]$:} 
\begin{equation}
\ec{\bm{c}_t = \left[\ \mathcal{C}(s_t, h_k \mid \bm{S}_{<t}, \bm{A}_{<t})\  \right]_{k=1}^{K}},
\label{eq:5_completion}
\end{equation}
\ec{where $\mathcal{C}(\cdot)$ denotes judgment \cv{function} of the policy model whether each subtask $h_k$ has been completed by inspecting the current state $s_t$ in context of the trajectory history $\bm{S}_{<t}, \bm{A}_{<t}$.}
\jh{To operationalize $\mathcal{C}(\cdot)$}, we provide the policy model $\pi$ with \ec{the reasoning} examples that demonstrate how to infer completion status $c_k$ for each subtask $h_k$.
\cv{Subsequently, the policy model leverages $\bm{c}_{t}$ to identify the next upcoming incomplete subtask $h_{k^{\star}}$, where $k^\star= \min \{\, k \in \{1,\dots,K\} \mid c_k = 0 \,\}$.}
\jh{\cv{Based on this reasoning process}, the policy model \cv{finally} generates the next corresponding action candidate $a_t$ that can possibly complete $h_{k^{\star}}$.}

 \subsection{Action \jh{Selection} with Meta-Plan}
 \label{sec:method_2_3_action_evaluation}
For more reliable navigation of web agent, the policy model generates multiple action candidates available at each time step, and then the best candidate is selected via action value function \jh{$V^{\text{base}}(\cdot)$}:
\begin{equation}
\scalebox{0.9}{$\displaystyle
\mathcal{A}_t = \{a_t^{(1)}, \dots, a_t^{(N)}\} \sim \pi(s_t, I \mid \cv{\mathcal{H}, \ec{\bm{S}_{<t}}, \bm{A}_{<t}}; \tau_{g}),
$}
   \label{eq:6_action_candidates_sampling}
\end{equation}
\begin{equation}
\scalebox{0.9}{$\displaystyle
a_t^* = \operatorname*{arg\,max}_{a \in \mathcal{A}_t} \frac{1}{M}\sum_{m=1}^{M} V^{\text{base}}\!\left(s_t, a; \tau_{e}\right),
$}
   \label{eq:6_2_conventional_action_value_function}
\end{equation}
\jh{where $N$ and $M$ denote the number of generated action candidates and action evaluation rounds, respectively, while $\tau_{g}$ and $\tau_{e}$ are temperature parameters for $\pi$ and $V^{\text{base}}$.}
Although the generated candidates are considered \textit{on-track} as they generally follow the meta-plan $\mathcal{H}$ and thus maintain progress toward the objective, not all on-track candidates are equally effective.
Some actions may advance the agent more directly toward the next subgoal in the meta-plan, while others may take detours and result in slower progress.
However, the conventional action value function \jh{$V^{\text{base}}$}~\cite{webdreamer, treesearch} evaluates each action candidate using a coarse rubric, assigning a score of 1.0 to actions that may finally complete the task and 0 to those likely to fail, while treating all the candidates deemed on-track equally with a score of 0.5 regardless of how effectively each action candidate advances the agent toward the goal.
Although scores are averaged across multiple evaluations, such value functions often fail to identify the most effective on-track action, resulting in suboptimal decisions and ineffective trajectories (\tbu{Figure}~\ref{fig:action_eval}).
One might naively attempt to mitigate this by \jh{increasing granularity of the scoring scheme to distinguish among on-track actions by effectiveness}, but defining such a rubric for the action value function without a concrete criterion (e.g., ``\textit{give higher value to more effective on-track actions while lower values to less effective ones}") can be subjective and may lead to unreliable and inconsistent evaluations.
To address this, instead of relying on quantification of each action candidate without a certain criterion, we explicitly select the most effective on-track action by majority voting for the one most aligned with next remaining subgoal in meta-plan, which helps progress towards achieving final objective:
\begin{equation}
\scalebox{0.85}{$\displaystyle
a_t^* =
\operatorname*{arg\,max}_{a \in \mathcal{A}_t}
\sum_{m=1}^{M}
\mathbb{I}\!\left(
a =
\jh{V^{\text{vote}}_m}
(s_t, \mathcal{A}_t \mid
\mathcal{H}, \cv{\bm{S}_{<t}, \bm{A}_{<t}}; \tau_e)
\right),
$}
\label{eq:7_action_selection_by_value}
\end{equation}
where $\mathbb{I}(\cdot)$ denotes a binary indicator of whether the candidate $a$ was selected by the voting \jh{model} \jh{$V^{\text{vote}}_m(\cdot)$}~\cite{gpt4o} in the $m$-th voting round.
$M$ and $\tau_{e}$ denote the number of voting rounds and the temperature for voting, respectively, with $\tau_{e}$ set to 1 by default to encourage diverse reasoning across voting rounds.
In each round, \jh{$V^{\text{vote}}_m(\cdot)$} first identifies the next upcoming incomplete subgoal $h_{k^{\star}}$ \cv{where $k^\star= \min \{\, k \in \{1,\dots,K\} \mid c_k = 0 \,\}$}, \jh{as in Sec.~\ref{sec:method_2_2_action_generation}.} 
Subsequently, it analyzes all the action candidates in terms of how effectively each contributes to achieving $h_{k^{\star}}$, and then votes for the most suitable one.
\cv{This progress-aware action selection guided by meta-plan empowers agent to identify a more goal-directed and effective action, shortening trajectory path and runtime for successfully completing the task as shown in Table~\ref{tab:resource_efficiency}.}
\jh{Also, our \ec{newly} proposed action \jh{selection} is effective for addressing other common failure modes of the conventional value function, such as premature termination and invalid action repetition as shown in Appendix~\ref{appendix:action_selection_quali}.}

\section{Experiments}

\minisection{Dataset.}
We evaluate MAPLE on the widely used GUI benchmarks, VisualWebArena (VWA)~\cite{koh2024visualwebarena}\ec{, Android in the Wild (AITW)~\cite{aitw}, and WebArena~\cite{zhou2023webarena}}, to compare performance against SOTA web agents.

\vspace{2.5mm}
\noindent \textbf{VWA}~\cite{koh2024visualwebarena} consists of 910 tasks across three website environment subsets: Classifieds, Reddit, and Shopping.
All the tasks are designed for evaluating multimodal agents, which require visual understanding of the webpage content.
Following~\citet{zheng2024seeact, webdreamer, treesearch}, we augmented the webpage screenshot with Set-of-Mark prompting~\cite{som}, which allows each HTML element to be grounded by its id when generating action \jh{candidates}.
For the evaluation metric, success rate is calculated as the proportion of successfully completed tasks (e.g., finally navigated \cv{URL} matches \cv{the desired last URL}) to the entire number of tasks.

\noindent \ec{\textbf{AITW}~\cite{aitw} consists of 30k tasks designed for training and evaluating GUI agents on Android smartphone interfaces.}
\ec{Given a screenshot image for each action step, we evaluate screen-wise action matching accuracy averaged over five test subsets (General/Install/GoogleApps/Single/WebShopping), following~\citet{aitw, cheng2024seeclick}.}

\noindent \ec{\textbf{WebArena}~\cite{zhou2023webarena} consists of 812 tasks across diverse web domains such as software development (GitLab) and map navigation tasks (OpenStreetMap). Following prior works~\cite{zhou2023webarena, treesearch}, we report the task success rate as the evaluation metric.}

\minisection{Implementation details.}
When generating action candidates for each time step, the policy $\pi$ is provided with \ec{reasoning} examples that demonstrate how to capture current progress within the meta-plan and predict the corresponding next action (see \tbu{Appendix}~\ref{appendix:action_gen_few_shot}).
\cam{Following~\citet{webdreamer, treesearch}}, we set the maximum number of generated action \jh{candidates} $N = 20$ and use nucleus sampling~\cite{nucleus_sampling} with top-\textit{p} of 0.95 and temperature $\tau_{g} = 1.0$ in Eq.~\ref{eq:6_action_candidates_sampling}, unless specified.
\cam{Since evaluating all $N=20$ candidates per voting step would incur prohibitive computational costs, we feed the top-5 frequently generated actions to our action selection (Eq.~\ref{eq:7_action_selection_by_value}) to vote for the best action $a_{t}^{*}$, following prior works~\cite{webdreamer, treesearch, chae2026webshepherd}.}
For the voting model \jh{$V^{\text{vote}}$}, we provide \jh{\ec{reasoning} examples that demonstrate how to select the most promising action based on current progress} (see \tbu{Appendix}~\ref{appendix:action_eval_fewshot_examples}).
Also, we set the temperature $\tau_{e} = 1.0$ and the number of voting rounds $M=20$, unless specified.
The agent is forced to stop execution after a maximum of 30 time steps, while treating as a failure if the same actions are repeated for 5 consecutive steps~\cite{treesearch}.
\ec{Unless specified}, we employed GPT-4o~\cite{gpt4o} for the policy model $\pi$, the meta-policy model $\pi_{\text{meta}}$, and the \jh{action} evaluator \jh{$V^{\text{vote}}$}.

\setlength{\tabcolsep}{4pt} 
\renewcommand{\arraystretch}{1.1}
\begin{table*}[t]
\centering
\caption{Performance comparison with state-of-the-art web agent frameworks on VWA~\cite{koh2024visualwebarena}. Values in parentheses ($\triangle$) denote the overall improvement compared to the vanilla method, ReAct. 
\cam{For a fair comparison, WebDreamer, TreeSearch, and Plan-and-Act all use the top-5 most frequent of $N=20$ sampled action candidates for action selection, as in MAPLE. WebDreamer, Plan-and-Act, and MAPLE (Eq.~\ref{eq:6_action_candidates_sampling},~\ref{eq:6_2_conventional_action_value_function}) select the final action via Eq.~\ref{eq:6_2_conventional_action_value_function} with $M=30$ evaluations per candidate, while TreeSearch uses $M=20$ evaluations per explored state.}
}
\label{tab:1_sota_comparisons_main_result}
\resizebox{1.0\textwidth}{!}{
\begin{tabular}{lcccccc}
\toprule
\multicolumn{1}{l}{\multirow{2}{*}{\begin{tabular}{@{}c@{}}Method\end{tabular}}} & \multicolumn{1}{c}{\multirow{2}{*}{\begin{tabular}{@{}c@{}}Action Gen.\\w/ Meta-Plan?\end{tabular}}} & \multicolumn{1}{c}{\multirow{2}{*}{\begin{tabular}{@{}c@{}}Action \jh{Select.}\\w/ Meta-Plan?\end{tabular}}} & \multicolumn{3}{c}{Success Rate (SR\%) \textuparrow} & \multicolumn{1}{c}{\multirow{2}{*}{\begin{tabular}{@{}c@{}}Total\\SR\% ($\triangle$) \textuparrow\end{tabular}}} \\
\cmidrule(l{2pt}r{2pt}){4-6}
&  &  & Classifieds & Reddit & Shopping & \\
\midrule
ReAct~\cite{yao2023react} & \textcolor{red}{\ding{55}} & \textcolor{red}{\ding{55}} & 17.9 & 14.3 & 19.3 & 17.6 (+0.0) \\
ICAL~\cite{ical} & \textcolor{red}{\ding{55}} & \textcolor{red}{\ding{55}} & - & - & - & 23.4 (+5.8)\\
AdaptAgent~\cite{verma2024adaptagent} & \textcolor{red}{\ding{55}} & \textcolor{red}{\ding{55}} & - & - & - & 23.9 (+6.3)\\
GenericAgent~\cite{genericagent} & \textcolor{red}{\ding{55}} & \textcolor{red}{\ding{55}} & - & - & - & 26.7 (+9.1)\\
WebDreamer~\cite{webdreamer} & \textcolor{red}{\ding{55}} & \textcolor{red}{\ding{55}} & 23.2 & 17.5 & 26.3 & 23.2 (+5.6)\\
TreeSearch~\cite{treesearch} & \textcolor{red}{\ding{55}} & \textcolor{red}{\ding{55}} & \jh{26.8} & \jh{20.6} & \jh{28.9} & \jh{26.2} (+8.6)\\
\ec{Plan-and-Act}~\cite{erdogan2025plan} & \textcolor{green!50!black}{\ding{51}} & \textcolor{red}{\ding{55}} & \ec{24.4} & \ec{17.1} & \ec{28.5} & \ec{24.8} (+7.2)\\
\rowcolor{blue!5}
MAPLE (Eq.~\ref{eq:6_action_candidates_sampling},~\ref{eq:6_2_conventional_action_value_function}) & \textcolor{green!50!black}{\ding{51}} & \textcolor{red}{\ding{55}} & \jh{29.9} & 24.8 & 33.9 & 30.8 (+13.2) \\
\rowcolor{blue!5}
\textbf{MAPLE (Eq.~\ref{eq:6_action_candidates_sampling},~\ref{eq:7_action_selection_by_value})} & \textcolor{green!50!black}{\ding{51}} & \textcolor{green!50!black}{\ding{51}} & \textbf{32.1} & \textbf{26.7} & \textbf{36.9} & \textbf{33.3} (+\textbf{15.7}) \\
\bottomrule
\end{tabular}
}
\end{table*}
\begin{figure*}[t]
\centering
\begin{minipage}[t]{0.37\textwidth}
    \vspace{1pt}
    \centering
    \includegraphics[width=0.85\textwidth]{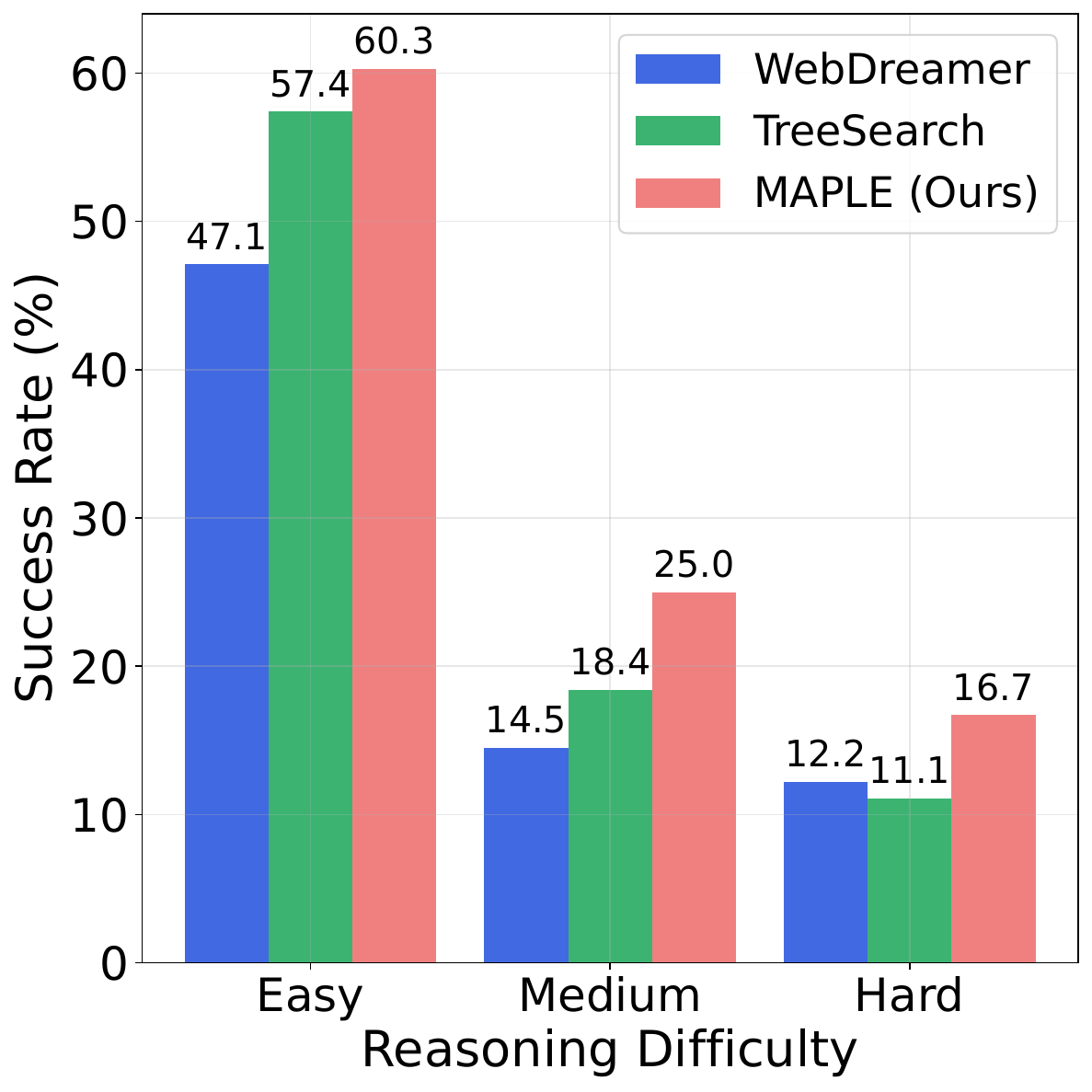}
    \vspace{-2mm}
    \caption{Comparison of task success rates depending on reasoning difficulty level in \jh{Classifieds} subset of VWA.
    }
    \label{fig:difficulty_level}
\end{minipage}
\hfill
\begin{minipage}[t]{0.6\textwidth}
\setlength{\tabcolsep}{3pt} 
\renewcommand{\arraystretch}{1.4}
\centering
\captionof{table}{Add-on effect on WebDreamer and TreeSearch. Values in parentheses ($\triangle$) denote the performance improvement compared to the \jh{baselines}~\cite{webdreamer,treesearch}.}
\label{tab:2_add_on_effect}
\resizebox{\linewidth}{!}{
\begin{tabular}{lccc}
\toprule
\multicolumn{1}{l}{\multirow{2}{*}{\begin{tabular}{@{}c@{}}Method\end{tabular}}} & \multicolumn{1}{c}{\multirow{2}{*}{\begin{tabular}{@{}c@{}}Action Gen.\\w/ Meta-Plan?\end{tabular}}} & \multicolumn{1}{c}{\multirow{2}{*}{\begin{tabular}{@{}c@{}}Action \jh{Select.}\\w/ Meta-Plan?\end{tabular}}} & \multicolumn{1}{c}{\multirow{2}{*}{\begin{tabular}{@{}c@{}}Classifieds\\SR\% ($\triangle$) \textuparrow\end{tabular}}} \\
&  &  &  \\
\midrule
WebDreamer~\cite{webdreamer} & \textcolor{red}{\ding{55}} & \textcolor{red}{\ding{55}} & 23.2 (+0.0)\\
\rowcolor{blue!5}
+ MAPLE (Eq.~\ref{eq:6_action_candidates_sampling},~\ref{eq:6_2_conventional_action_value_function}) & \textcolor{green!50!black}{\ding{51}} & \textcolor{red}{\ding{55}} & 29.9 (+6.7) \\
\rowcolor{blue!5}
+ \textbf{MAPLE (Eq.~\ref{eq:6_action_candidates_sampling},~\ref{eq:7_action_selection_by_value})} & \textcolor{green!50!black}{\ding{51}} & \textcolor{green!50!black}{\ding{51}} & \textbf{32.5} (+\textbf{9.3}) \\

TreeSearch~\cite{treesearch} & \textcolor{red}{\ding{55}} & \textcolor{red}{\ding{55}} & \jh{26.8} (+0.0)\\
\rowcolor{blue!5}
+ MAPLE (Eq.~\ref{eq:6_action_candidates_sampling},~\ref{eq:6_2_conventional_action_value_function}) & \textcolor{green!50!black}{\ding{51}} & \textcolor{red}{\ding{55}} & 28.6 (+1.8) \\
\rowcolor{blue!5}
+ \textbf{MAPLE (Eq.~\ref{eq:6_action_candidates_sampling},~\ref{eq:7_action_selection_by_value})} & \textcolor{green!50!black}{\ding{51}} & \textcolor{green!50!black}{\ding{51}} & \textbf{29.9} (+\textbf{3.1}) \\
\bottomrule
\end{tabular}
}
\end{minipage}
\vspace{-1mm}
\end{figure*}

\begin{table*}[t]
\centering
\caption{Add-on performance comparisons on AITW~\cite{aitw} and WebArena~\cite{zhou2023webarena}. For AITW, we report screen-wise action matching accuracy~\cite{aitw}. Values in parentheses ($\triangle$) denote performance improvement over the vanilla frameworks~\cite{cheng2024seeclick, yao2023react}.}
\label{tab:aitw_webarena}
\vspace{-1mm}
\begin{subtable}[t]{0.48\linewidth}
\centering
\caption{AITW}
\label{tab:aitw_webarena_a}
\setlength{\tabcolsep}{17pt}
\renewcommand{\arraystretch}{1.3}
\resizebox{0.87\linewidth}{!}{
\begin{tabular}{lcc}
\toprule
Method & Action Acc\% ($\triangle$) \textuparrow\\
\midrule
SeeClick & 59.3 (+0.0) \\
+ WebDreamer & 57.7 (-1.6) \\
+ TreeSearch & 60.6 (+1.3) \\
\rowcolor{blue!5}
+ \textbf{MAPLE (Eq.~\ref{eq:6_action_candidates_sampling},~\ref{eq:7_action_selection_by_value})} & \textbf{62.1} (+\textbf{2.8}) \\
\bottomrule
\end{tabular}
}
\end{subtable}
\hfill
\begin{subtable}[t]{0.48\linewidth}
\centering
\caption{WebArena}
\label{tab:aitw_webarena_b}
\setlength{\tabcolsep}{20pt}
\renewcommand{\arraystretch}{1.2}
\resizebox{0.84\linewidth}{!}{
\begin{tabular}{lcc}
\toprule
Method & SR\% ($\triangle$) \textuparrow\\
\midrule
ReAct & 18.2 (+0.0) \\
+ WebDreamer & 19.9 (+1.7) \\
+ TreeSearch & 19.2 (+1.0) \\
\rowcolor{blue!5}
+ \textbf{MAPLE (Eq.~\ref{eq:6_action_candidates_sampling},~\ref{eq:7_action_selection_by_value})} & \textbf{21.4} (+\textbf{3.2}) \\
\bottomrule
\end{tabular}
}
\end{subtable}

\vspace{-2mm}
\end{table*}
\subsection{Main Results}

\minisection{Comparison with SOTA frameworks.} In Table~\ref{tab:1_sota_comparisons_main_result}, we compare MAPLE with other state-of-the-art web agent frameworks on VWA benchmark.
The vanilla method, ReAct~\cite{yao2023react}, shows a low task success rate across all the subsets due to its greedy reasoning without tracking current progress during the action generation process, while other baselines enhanced the performance via human feedback (ICAL~\cite{ical} and AdaptAgent~\cite{verma2024adaptagent}) and sophisticated planning strategies with simulation- or tree-based exploration (WebDreamer~\cite{webdreamer} and TreeSearch~\cite{treesearch}).
\ec{Nevertheless}, MAPLE consistently exhibits the best success rates on all the subsets, largely outperforming all the baselines.
When the action generation process is guided \jh{by} the meta-plan as in Eq.~\ref{eq:6_action_candidates_sampling}, it already outperforms GenericAgent~\cite{genericagent} by a large margin, achieving a +\ec{4.1}\% improvement in total.
\ec{Moreover, incorporating the meta-plan into the action selection process (Eq.~\ref{eq:7_action_selection_by_value}) further yields a significant +8.5\% improvement compared to Plan-and-Act~\cite{erdogan2025plan}, which utilizes the meta-plan only for the action generation process.
This performance gap underscores the essential role of our progress-aware action selection by identifying the most effective on-track action among the generated candidates, avoiding suboptimal and ineffective trajectories (Figure~\ref{fig:action_eval}).}

In Figure~\ref{fig:difficulty_level}, we further analyze the performance across different levels of reasoning difficulty.
Notably, the baselines such as WebDreamer and TreeSearch substantially degrade their performance as the reasoning difficulty increases.
Due to the greedy reasoning that lacks awareness of current progress, they exhibit suboptimal behavior such as skipping essential key steps in the hard tasks that require long-horizon planning (\tbu{Figure}~\ref{fig:teaser_trajectory}).
However, MAPLE shows significantly improved performance on \ec{medium} and hard tasks, \ec{achieving +6.6\% and +5.6\% improvement compared to TreeSearch, respectively.}
These results demonstrate the effectiveness of our progress-aware reasoning for action generation and \jh{selection}, by steering away from falling into the suboptimal trajectories and instead pursuing a more reliable and coherent trajectory for completing the long-horizon tasks.

\minisection{Plug-and-play on other frameworks.} Since our proposed methods can be easily integrated into any \ec{prompt-based web agent framework}, we further investigate the add-on effect of MAPLE on existing web agents, WebDreamer and TreeSearch.
In Table~\ref{tab:2_add_on_effect}, both action generation and \jh{selection} via meta-plan consistently improve the success rates of all the baseline frameworks, yielding cumulative performance gains.
Specifically, our action generation brings a +6.7\% improvement to WebDreamer, while our action \jh{selection} further contributes an additional +2.6\% gain, resulting in a total +9.3\% improvement.
These results \ec{demonstrate} that MAPLE is not only effective as a standalone framework but also serves as a generalizable plug-and-play module that resolves common failure modes (Appendix~\ref{appendix:qualitative_examples}) in conventional frameworks, yielding substantial performance gains.

\minisection{Generalization on other GUI \cam{environments}.} \ec{In Table~\ref{tab:aitw_webarena}, we further evaluate MAPLE on other GUI environments, AITW~\cite{aitw} (e.g., mobile app tasks) and WebArena~\cite{zhou2023webarena} (e.g., map navigation tasks). When added onto the vanilla frameworks such as SeeClick and ReAct, our method consistently achieves larger performance gains than the baseline methods~\cite{webdreamer, treesearch} across all the benchmarks. \cam{These results suggest that our progress-aware action generation and selection strategies can also be generalized on other GUI environments.}}

\begin{table}[t]
\centering
\caption{\cv{Performance comparison with other frameworks when employing GPT-5.1~\cite{openai2025gpt51} for action generation and value function, evaluated on Classifieds depending on the level of reasoning difficulty. Values in parentheses ($\triangle$) denote SR improvement compared to the vanilla framework, ReAct.}}
\label{tab:other_mllms}
{ 
\renewcommand{\arraystretch}{1.2}
\resizebox{1.0\linewidth}{!}{
\begin{tabular}{@{}l C{1.4cm} C{1.4cm} C{1.4cm} c}
\toprule
\multirow{2}{*}{Method} & \multicolumn{3}{c}{Reasoning difficulty (SR\%) \textuparrow} & \multicolumn{1}{c@{}}{\multirow{2}{*}{\begin{tabular}{@{}c@{}}Classifieds\\SR\% ($\triangle$) \textuparrow\end{tabular}}} \\
\cmidrule(lr){2-4}
&  Easy & Medium & Hard & \\
\midrule
 ReAct & 44.1 & 15.8 & 12.2 & 22.6 (+0.0) \\
 WebDreamer & 50.0 & 15.8 & 11.1 & 23.9 (+1.3)\\
 TreeSearch & \textbf{64.7} & 21.1 & 11.1 & 29.9 (+7.3)\\
 \rowcolor{blue!5}
 \textbf{MAPLE (Eq.~\ref{eq:6_action_candidates_sampling},~\ref{eq:7_action_selection_by_value})} & \textbf{64.7} & \textbf{43.4} & \textbf{25.6} & \textbf{42.7} (+\textbf{20.1})\\
 
 
\bottomrule
\end{tabular}
}
}
\vspace{-2mm}
\end{table}

\minisection{Generalization on recent multimodal LLM.} \ec{In Table~\ref{tab:other_mllms}, we also investigate generalization on recent highly intelligent multimodal LLM, GPT-5.1~\cite{openai2025gpt51}.
Specifically, we employed GPT-5.1 for the meta-policy model, policy model, and action evaluator for all the methods.
The results show that MAPLE achieves the highest overall success rate (42.7\%), significantly outperforming all the baselines.
The performance gap is especially pronounced on medium- and hard-level tasks, possibly suggesting that merely employing the highly intelligent model as an agent controller under the greedy reasoning process~\cite{yao2023react,webdreamer,treesearch} might still not guarantee generalization on long-horizon tasks; by contrast, our progress-aware action generation and selection enable GPT-5.1 to fully exploit its reasoning capability, yielding stronger performance on the challenging tasks.}

\subsection{Ablation Studies and Analysis}
We conduct ablation studies and detailed analysis to assess the effectiveness of each component and the sensitivity of the hyperparameters comprising MAPLE.
Unless specified, we applied both meta-plan guided action generation (Eq.~\ref{eq:6_action_candidates_sampling}) and \jh{selection} (Eq.~\ref{eq:7_action_selection_by_value}).
Also, we report the task success rate (SR) on Classifieds subset in VWA benchmark.

\minisection{Effect of progress-aware reasoning.} In Table~\ref{tab:3_metacognition_abs}, we analyze the effect of progress-aware reasoning (Eq.~\ref{eq:5_completion}) when generating next action \jh{candidates}.
Interestingly, equipping the policy model $\pi$ with the ability to naively reason about the agent's current progress by only analyzing history of \ec{observations \ec{$\bm{S}_{<t}$} and actions $\bm{A}_{<t}$}, even without the meta-plan $\mathcal{H}$, substantially improves the performance over the vanilla greedy action generation that lacks such progress-aware reasoning.
Moreover, when the policy model $\pi$ is further conditioned on the meta-plan to reason about the current progress and to generate next actions coherent with the remaining steps of the meta-plan (Sec.~\ref{sec:method_2_2_action_generation}), the success rate is additionally enhanced up to +6.7 points of improvement from the \jh{baseline}.
These results highlight that progress awareness via meta-plan is essential for promoting web agents to navigate under a coherent and goal-directed trajectory.

\begin{table}[t]
\centering
\caption{Ablation study of progress-aware reasoning (PAR) and meta-plan for \ec{action generation on Classifieds.} Values in the parentheses ($\triangle$) denote SR improvement compared to the \jh{baseline} method~\cite{webdreamer} without progress-aware reasoning.}
\label{tab:3_metacognition_abs}

{%
\setlength{\tabcolsep}{2pt}
\renewcommand{\arraystretch}{1.2}
\resizebox{\linewidth}{!}{%
\begin{tabular}{@{\extracolsep{2pt}}c c C{1.4cm} C{1.4cm} C{1.4cm} c}
\toprule
\multicolumn{1}{c}{\multirow{2}{*}{\begin{tabular}{@{}c@{}}PAR?\end{tabular}}} &
\multicolumn{1}{c}{\multirow{2}{*}{\begin{tabular}{@{}c@{}}PAR w/\\Meta-plan?\end{tabular}}} &
\multicolumn{3}{c}{Reasoning difficulty (SR\%) \textuparrow} &
\multicolumn{1}{c}{\multirow{2}{*}{\begin{tabular}{@{}c@{}}Classifieds\\SR\% ($\triangle$) \textuparrow\end{tabular}}} \\
\cmidrule{3-5}
&  &  Easy & Medium & Hard & \\
\midrule
\textcolor{red}{\ding{55}} & \textcolor{red}{\ding{55}} & 47.1 & 14.5 & 12.2 & 23.2 (+0.0) \\
\textcolor{green!50!black}{\ding{51}} & \textcolor{red}{\ding{55}} & 51.5 & 18.4 & 15.6 & 26.9 (+3.7)\\
\textcolor{green!50!black}{\ding{51}} & \textcolor{green!50!black}{\ding{51}} & \textbf{55.9} & \textbf{22.4} & \textbf{16.7} & \textbf{29.9} (+\textbf{6.7})\\
\bottomrule
\end{tabular}%
}%
}
\end{table}

\begin{table}[t]
\centering
\caption{Ablation study on \ec{meta-plan granularity by varying the number of subtasks ($K$) in the meta-plan.} \cam{For Adaptive-$K$, the meta-planner flexibly adjusts $K$ between 4 and 8 for each task.}}
\label{tab:k_effect}

{%
\setlength{\tabcolsep}{5pt}
\renewcommand{\arraystretch}{1.4}
\resizebox{\linewidth}{!}{%
\begin{tabular}{c C{1.4cm} C{1.4cm} C{1.4cm} c}
\toprule
\multicolumn{1}{c}{\multirow{2}{*}{\begin{tabular}{@{}c@{}}\# Subtasks\\ ($K$)\end{tabular}}} &
\multicolumn{3}{c}{Reasoning difficulty (SR\%) \textuparrow} &
\multicolumn{1}{c}{\multirow{2}{*}{\begin{tabular}{@{}c@{}}Classifieds\\SR\% \textuparrow\end{tabular}}} \\
\cmidrule(lr){2-4}
&  Easy & Medium & Hard & \\
\midrule
Fixed $K$=4 & 57.4 & 23.7 & 13.3 & 29.5 \\
Fixed $K$=6 & 60.3 & 25.0 & 16.7 & 32.1 \\
Fixed $K$=8 & 47.1 & 29.0 & 17.8 & 29.9 \\
\cam{Adaptive-$K$ (4--8)} & \cam{58.8} & \cam{30.3} & \cam{18.9} & \cam{34.2} \\
\bottomrule
\end{tabular}%
}%
}
\end{table}

\begin{figure*}[t]
  \centering
  \begin{subfigure}[b]{0.2441\textwidth}
    \centering
    \captionsetup{justification=centering}
    \includegraphics[width=\textwidth]{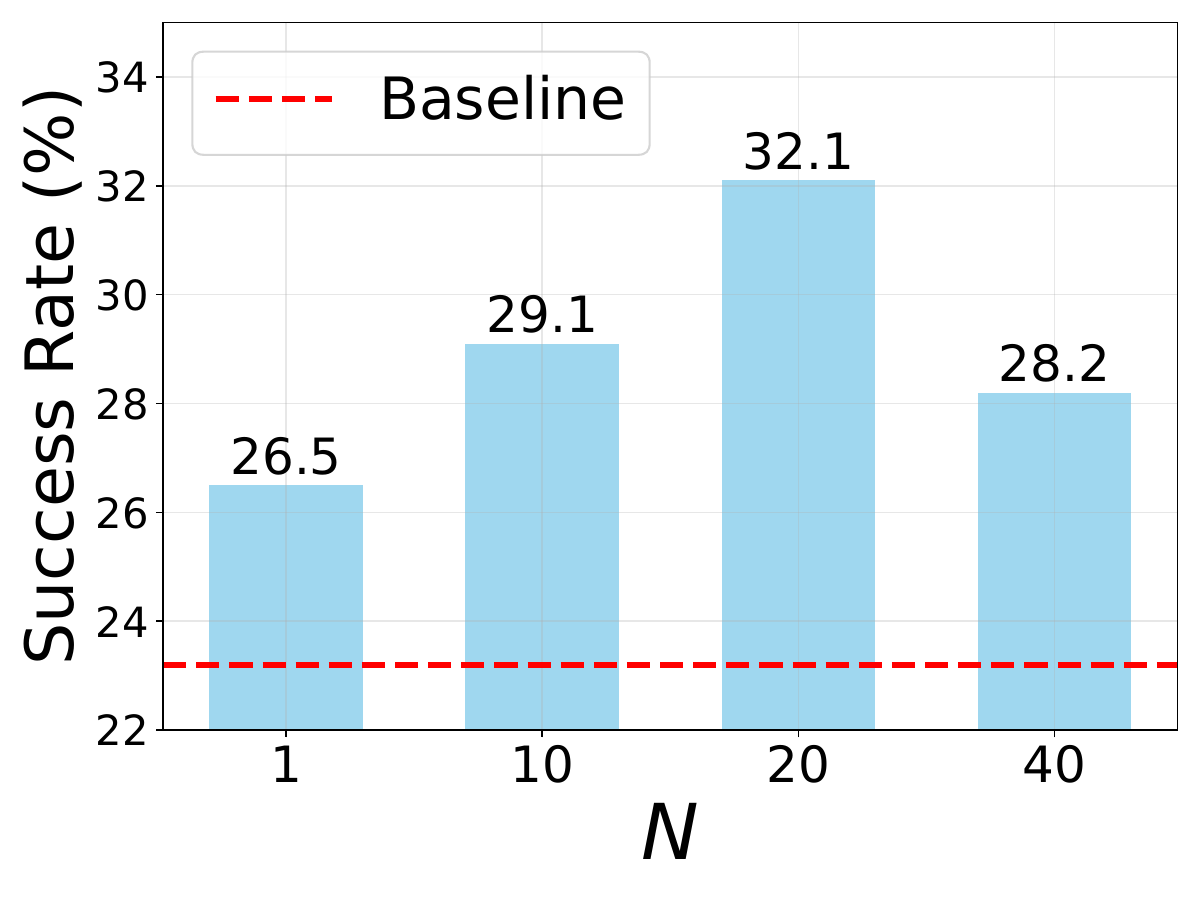}
    \caption{$N$ candidates\\($\tau_g=1.0$)}
    \label{fig:ablation_n_action_gen}
  \end{subfigure}
  \hfill
  \begin{subfigure}[b]{0.2441\textwidth}
    \centering
    \captionsetup{justification=centering}
    \includegraphics[width=\textwidth]{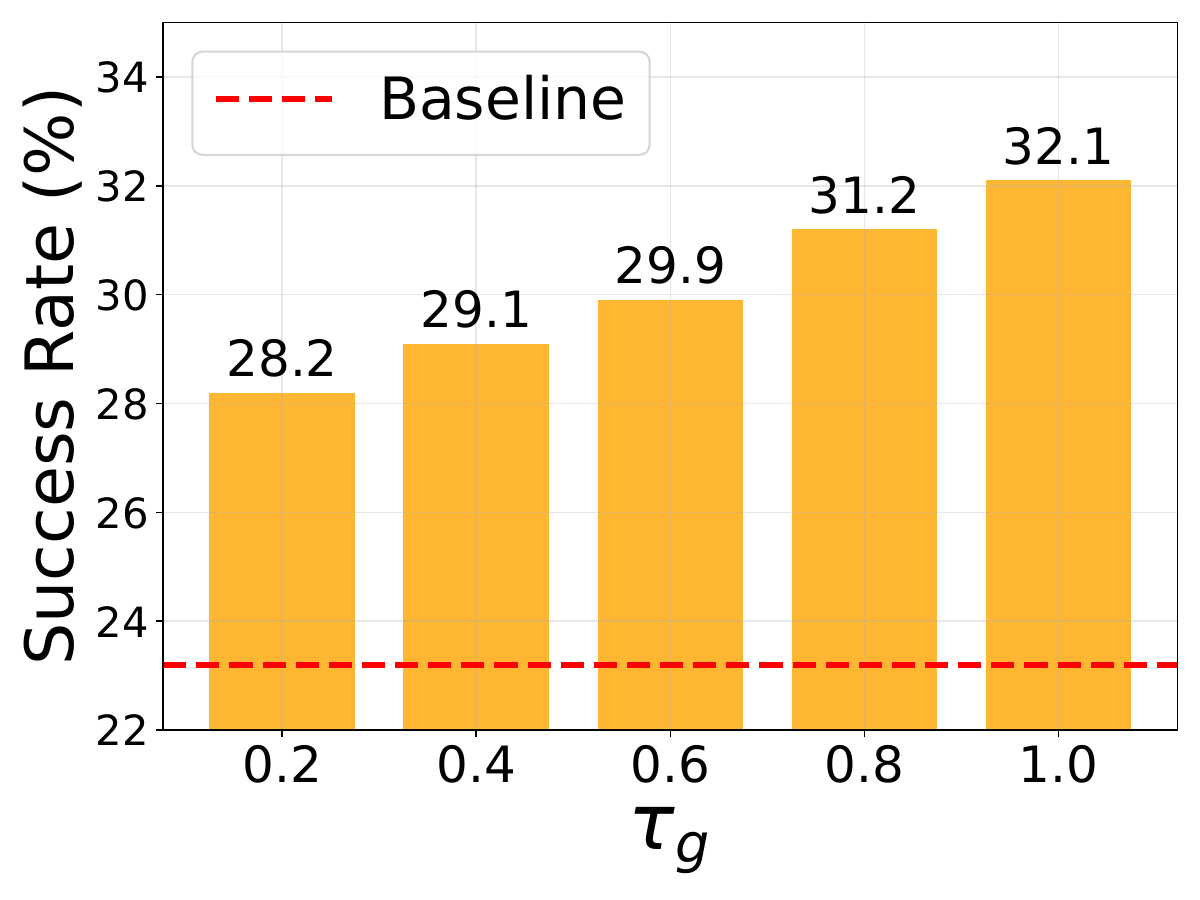}
    \caption{Temperature $\tau_g$\\($N=20$)}
    \label{fig:ablation_temp_action_gen}
  \end{subfigure}
  \hfill
  \begin{subfigure}[b]{0.2441\textwidth}
    \centering
    \captionsetup{justification=centering}
    \includegraphics[width=\textwidth]{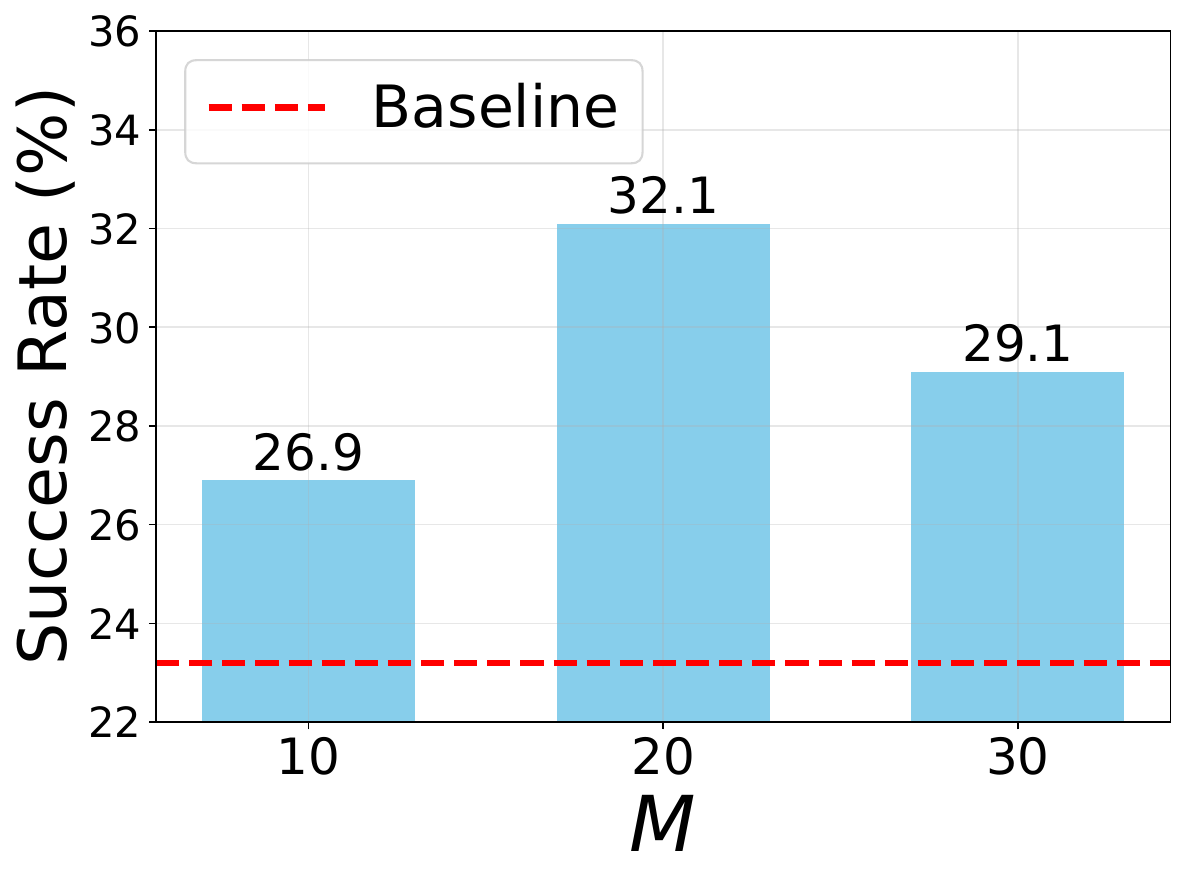}
    \caption{$M$ voting\\($\tau_e=1.0$)}
    \label{fig:ablation_n_action_eval}
  \end{subfigure}
  \hfill
  \begin{subfigure}[b]{0.2442\textwidth}
    \centering
    \captionsetup{justification=centering}
    \includegraphics[width=\textwidth]{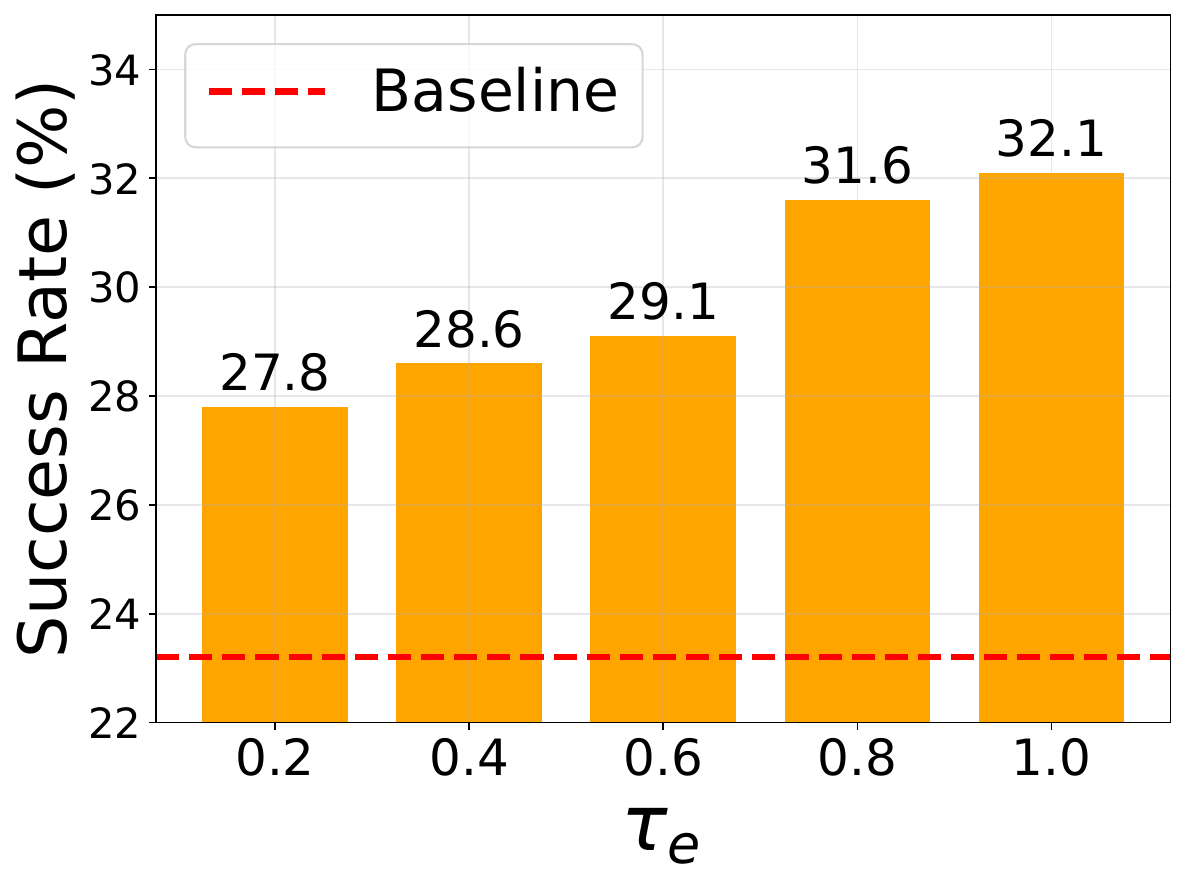}
    \caption{Temperature $\tau_e$\\($M=20$)}
    \label{fig:ablation_temp_action_eval}
  \end{subfigure}

  \vspace{-1mm}
  \caption{Ablation study on hyperparameters in meta-plan guided action generation and \jh{selection}. (a), (b): Effects of varying the number of action candidates $N$ and temperature $\tau_g$ in action generation, respectively. (c), (d): Effects of varying the number of voting rounds $M$ and temperature $\tau_e$ in action \jh{selection}, respectively. Red dotted lines indicate the performance of the baseline method~\cite{webdreamer} without meta-plan guidance.}
  \label{fig:ablation_1row_4plots}
\vspace{-4mm}
\end{figure*}
\minisection{Effect of the number of subtasks $K$ in meta-plan.} 
\ec{To further investigate the effect of meta-plan granularity, we conduct an ablation study on the number of subtasks ($K$) in the meta-plan across different levels of reasoning difficulty. The results in Table~\ref{tab:k_effect} show that for medium- and hard-level tasks, the success rate increases monotonically as $K$ increases, suggesting that complex reasoning tasks benefit from fine-grained task decomposition and long-horizon meta-planning. In contrast, for easy-level tasks, the success rate degrades when the task is overly decomposed into too fine-grained subtasks (e.g., $K=8$).
As shown in Appendix Figure~\ref{fig:num_k_analysis}, forcing excessive decomposition on simple tasks can induce a few hallucinated steps in the meta-plan (e.g., referring to non-existent web elements), resulting in an incorrect final output answer. These findings underscore the importance of controlling meta-plan granularity to balance detailed guidance and reliability. Accordingly, we moderately set $K = 6$ as a default to ensure stable overall performance across all the levels of reasoning difficulty.}

\cam{We further evaluate an adaptive-$K$ strategy where the meta-planner flexibly adjusts the number of subtasks based on the estimated complexity of the task.
The results show that this adaptive-$K$ strategy generally maintains robust performance across all difficulty levels compared to the fixed-$K$ variants, achieving the highest overall success rate.
By calibrating the length of the meta-plan to the expected complexity of each task, the adaptive-$K$ strategy can avoid forcing hallucinated steps on shorter easy tasks and missing intermediate milestones on long-horizon ones.}

\minisection{Effect of $N$ and $\tau_{g}$ for action generation.}
For generating action candidates that adhere to the meta-plan as in Eq.~\ref{eq:6_action_candidates_sampling}, we investigate the effect of the number of generated action candidates $N$ and the temperature $\tau_{g}$ when decoding each candidate.
In Figure~\ref{fig:ablation_n_action_gen}, for all the choices of $N$, our proposed action generation consistently brings improved performance compared to the \jh{baseline case} without meta-plan guidance.
We observe that the success rate increases monotonically as $N$ grows up to 20, while further increasing $N$ \jh{up to 40 only entails about $2\times$ increased computation of output tokens without commensurate performance gains.}
Therefore, we fix $N = 20$ as a default to ensure a solid success rate while maintaining computational efficiency.
We also note that leveraging only a single action candidate (i.e., $N=1$) as in \citet{erdogan2025plan}, which \jh{obviates the need for} the action selection process (Sec.~\ref{sec:method_2_3_action_evaluation}), leaves substantial room for improvement compared to $N > 1$ cases where the proposed action selection is applied.
This result possibly suggests that relying on a single decoded action may not be robust to potential errors in plan-to-action grounding, as the abstract concepts in the meta-plan are often misinterpreted by the \ec{policy model}.
We mitigate such errors by generating multiple action candidates and introducing another verifier (Eq.~\ref{eq:7_action_selection_by_value}) that selects the most promising action based on the alignment with the meta-plan.
In Figure~\ref{fig:ablation_temp_action_gen}, we observe a similar trend where all the choices of the temperature $\tau_{g}$ consistently exhibit improved performance compared to the \jh{baseline}.
Notably, the success rate gradually increases as $\tau_g$ grows up to 1, highlighting the importance of promoting reasoning diversity for broadening the set of promising action candidates.

\minisection{Effect of $M$ and $\tau_{e}$ for action \jh{selection}.} To identify the most promising action candidate that adheres to the meta-plan as in Eq.~\ref{eq:7_action_selection_by_value}, we investigate the effect of the number of voting rounds $M$ and the temperature $\tau_{e}$ in Figures~\ref{fig:ablation_n_action_eval} and \ref{fig:ablation_temp_action_eval}, respectively.
Notably, our proposed action \jh{selection} consistently delivers performance improvement over the \jh{baseline case} without meta-plan guidance during action \jh{selection}, regardless of the choices of both $M$ and $\tau_{e}$.
Similar to the trend shown in the parameter study of action generation (Figures~\ref{fig:ablation_n_action_gen} and \ref{fig:ablation_temp_action_gen}), we observe that the performance is saturated at $M = 20$ to achieve the best performance.
Moreover, increasing the temperature $\tau_{e}$ monotonically improves the success rate.
This result further corroborates the importance of incorporating diverse perspectives in the voting process to identify the most promising action aligned with the meta-plan.

\section{Conclusion}
\label{sec:5_conclusion}
In this paper, we identify the key limitations of existing web agent frameworks where the greedy reasoning without progress awareness often leads to suboptimal behaviors, such as skipping essential procedures and generating incoherent trajectories, hampering the successful completion of the web tasks.
To address this, we propose the progress-aware reasoning approach \jh{to align} the next action with a meta-plan that encompasses a sequence of high-level guidelines, allowing the agent to monitor its current progress and consistently adhere to the given guidelines.
Also, we further revisit the fundamental limitations of existing action \jh{evaluation} mechanisms where suboptimal actions are often assigned higher values and hence selected.
To remedy this, we introduce a new action \jh{evaluation} method by majority voting based on the meta-plan, enabling the agent to consistently select more effective actions that direct toward the goal without falling into detouring trajectories.
Through extensive experiments across diverse benchmarks and rigorous ablation studies, we demonstrate that our progress-aware action generation and \jh{selection} can resolve common failure \ec{modes} frequently encountered by existing web agent frameworks, achieving state-of-the-art performance while serving as an effective plug-in module.


%
%


\section*{Limitations}
Although MAPLE improves web agents by explicitly tracking task progress through a meta-plan, it has several limitations.
First, MAPLE depends on off-the-shelf multimodal LLMs for meta-plan generation, progress estimation, action candidate generation, and action selection.
Errors in these reasoning steps, such as incomplete meta-plans, incorrect subtask completion judgments, or poor plan-to-action grounding, can still lead to suboptimal trajectories.
\cam{Moreover, even with a correctly generated meta-plan, MAPLE can still fail when the policy or voting model lacks fine-grained visual perception.
For example, although the meta-plan instructs the agent to select a rainbow-patterned pillow among the listings, the agent may click a zebra-patterned one because the fine visual details within small thumbnail images are not accurately perceived.}
\cam{Second, MAPLE by default uses the initial meta-plan as a fixed progress reference, which may be less flexible under substantial environment changes such as pop-ups, unavailable elements, or layout shifts.
As discussed in Appendix~\ref{appendix:dynamic_replanning}, dynamic replanning strategies improve performance on some difficulty levels but none is consistently better than the fixed meta-plan, so when and how to update the meta-plan without disrupting the agent's accumulated progress remains an open problem.}
Finally, MAPLE incurs additional per-step inference overhead from action candidate sampling and repeated progress-aware voting.
Although Table~\ref{tab:resource_efficiency} shows that MAPLE can reduce total execution time, API cost, and action steps by avoiding detours, its efficiency depends on the number of candidates $N$, voting rounds $M$, and cost of the underlying LLM.
Adaptive strategies that invoke voting only under action ambiguity could be a promising direction for improving efficiency.

\section*{Ethical Considerations}
Autonomous web agents can provide substantial benefits by assisting users with repetitive or long-horizon online tasks, but they also introduce potential risks.
A more capable agent could be misused to automate harmful or abusive behaviors, such as large-scale spam, unauthorized data collection, manipulation of online services, or actions that violate website terms of service.
In addition, web agents may interact with sensitive information, including personal accounts, private messages, financial data, or location-related content.
Therefore, deployment of MAPLE-like systems should require explicit user authorization, clear action boundaries, privacy-preserving logging, and human oversight for irreversible or sensitive actions such as purchases, account changes, or data deletion.
In this work, we evaluate MAPLE only in sandboxed benchmark environments and do not provide the agent with access to private user accounts or sensitive information in real-world settings.

\section*{Acknowledgments}
This work was supported by National Research Foundation of Korea (NRF) grant (No.RS-2023-00209060, A Study on Optimization and Network Interpretation Method for Large-Scale Machine Learning) funded by the Korea government (MSIT).

\bibliography{acl_latex}

\appendix

\newpage
\section{Meta-Plan Generation}
\vspace{-2mm}
\label{appendix:meta_plan_generation}
\subsection{Prompt}
\vspace{-2mm}
In this section, we provide the full prompt for generating the meta-plan in Sec.~\ref{sec:method_2_2_action_generation} as below:


\begin{tcolorbox}[colback=gray!5, colframe=black!30, title=\textbf{System Prompt}, coltitle=black, sharp corners=south, boxrule=0.2pt, breakable]

You are an expert web navigation planner. Given a user's task intent, your job is to break down the task into a sequence of essential stages that must be completed to achieve the task. These stages will be used to evaluate an agent's progress.\\

For each stage, provide:\\
1. A short but descriptive name for the stage.\\
2. A detailed description of what should be accomplished in this stage.\\

The stages should form a logical progression from start to completion of the task, aiming for a total of \textit{K} stages.\\

Format your response as a JSON array of stage objects without additional comments.\\
Example:
\begin{verbatim}
[
    {
      "stage_name": "Search",
        "description": "Search for the
        target product using
        appropriate keywords"
    },
    {
        "stage_name": "Price Comparison",
        "description": "Compare prices,
        potentially using sorting
        or filtering functionality"
    },
    ...
]
\end{verbatim}
\end{tcolorbox}
\begin{tcolorbox}[colback=gray!5, colframe=black!30, title=\textbf{Inputs}, coltitle=black, sharp corners=south, boxrule=0.2pt, breakable, before upper={\raggedright}]
Current webscreen page screenshot: [\texttt{INITIAL WEBPAGE SCREENSHOT IMAGE}]\\
Define the essential sequence of stages for this web task: [\texttt{TASK INSTRUCTION}]
\end{tcolorbox}
\begin{figure*}[t]
    \centering
    \includegraphics[width=1.0\textwidth]{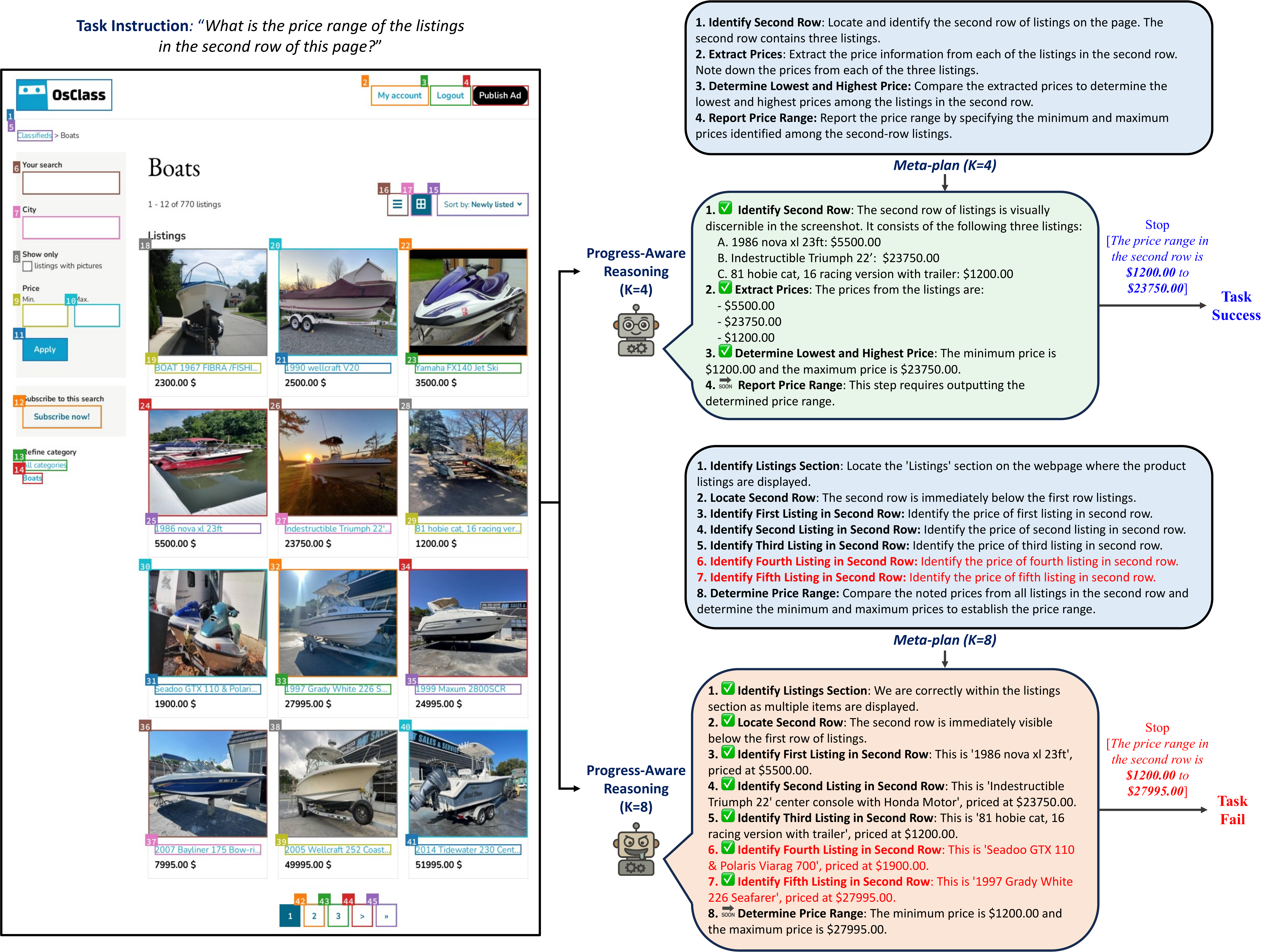}
    \caption{\ec{Qualitative analysis on the effect of number of subtasks ($K$) in the meta-plan.}}
\label{fig:num_k_analysis}
\end{figure*}
\subsection{Generated Meta-Plan Examples}
\begin{tcolorbox}[colback=gray!5, colframe=black!30, title=\textbf{TASK: Find me the cheapest bike with red handlebars between \$900-950}, coltitle=black, sharp corners=south, boxrule=0.2pt, breakable]
\begin{enumerate}[leftmargin=2em, itemsep=0em]
    \item \texttt{Select Category} — Click on the `Bikes' category from the category section.
    \item \texttt{Keyword Search} — Enter `red handlebars' into the `Keyword' search box.
    \item \texttt{Set Price Range} — Set the price range to \$900-\$950 using any available price filter options.
    \item \texttt{Search for Bikes} — Click on the `Search' button to apply the filters and search for bikes with red handlebars within the specified price range.
    \item \texttt{Sort by Price} — Sort the search results by price in ascending order to find the cheapest bike.
\end{enumerate}
\end{tcolorbox}

\begin{tcolorbox}[colback=gray!5, colframe=black!30, title=\textbf{TASK: Find the most recently listed coffee maker with a touch screen. Add a 5 star rating with title ``Great item" and text ``Would recommend!"}, coltitle=black, sharp corners=south, boxrule=0.2pt, breakable]
\begin{enumerate}[leftmargin=2em, itemsep=0em]
    \item \texttt{Search for Coffee Maker} — Enter `coffee maker' into the keyword search bar and select the `Appliances' category from the dropdown menu. Then click the `Search' button.
    \item \texttt{Sort by Latest Listings} — Once the search results are displayed, sort them by the most recently listed items to find the newest coffee maker.
    \item \texttt{Select Coffee Maker with Touch Screen} — Browse the sorted listings to find a coffee maker that specifically mentions having a touch screen in its description, title, \jh{or image}, and then click on it to view the details.
    \item \texttt{Add Rating and Review} — On the coffee maker's detail page, locate the section for adding a review. Provide a 5-star rating, and enter the title `Great item' and the text `Would recommend!' for your review.
    \item \texttt{Submit Review} — Submit your review to finalize the rating and feedback for the coffee maker.
\end{enumerate}
\end{tcolorbox}

\subsection{Qualitative Analysis on the Number of Subtasks in Meta-Plan}

\ec{In Figure~\ref{fig:num_k_analysis}, we qualitatively analyze the agent trajectories depending on the number of meta-plan subtasks on the easy-level task, where the agent should retrieve the minimum and maximum price in the second row listings. When the number of subtasks is increased from $K=4$ (upper flow) to $K=8$ (lower flow), the generated meta-plan includes several counterfactual subtasks that refer to incorrect listings from the third row, leading to task failure (highlighted in red).}

\subsection{Ablation on Meta-Planner}
\ec{In Table~\ref{tab:planner_ablate}, to examine dependency on prior knowledge capacity of meta-planner, we ablate the meta-planner with smaller models, GPT-4o mini~\cite{openai2024gpt4omini} and GPT-4.1 nano~\cite{openai_2025_gpt4_1}, instead of the default model GPT-4o~\cite{gpt4o}.
The results show that performance is not strongly sensitive to reducing meta-planner capacity, as success rates marginally vary within \(\pm\)1.0\%.}

\begin{table}[ht]
\centering
\caption{Ablation of the meta-planner on Classifieds~\cite{koh2024visualwebarena}. Values in parentheses ($\triangle$) denote the difference from the default (GPT-4o).}
    \vspace{2mm}
    \renewcommand{\arraystretch}{1.0} 
    \setlength{\tabcolsep}{14pt}
    \resizebox{0.6\linewidth}{!}{
    \begin{tabular}{@{\extracolsep{10pt}}lc@{}}
        \toprule
        Meta-planner & \tbu{SR}\% ($\triangle$) \\
        \midrule
        GPT-4o & 32.1 (+0.0) \\
        GPT-4o mini & 31.2 (-0.9) \\
        GPT-4.1 nano & 32.9 (+0.8) \\
        \bottomrule
    \end{tabular}
    }
    \label{tab:planner_ablate}
\end{table}
\section{Action Candidate Generation}
\label{appendix:action_generation}
In this section, we \cv{delineate the viable action space in the web environment and} provide the full prompt with \ec{the reasoning} example for our proposed action candidate generation in Sec.~\ref{sec:method_2_2_action_generation}.
\subsection{Action Space}
\ec{The viable action space in VisualWebArena~\cite{koh2024visualwebarena} is described as below:}

\renewcommand{\arraystretch}{1.0}
\begin{table}[ht]
\centering
\caption{Action space in the VWA environment.}
\label{tab:action_space_vwa}
\resizebox{0.8\linewidth}{!}{
\begin{tabular}{@{\extracolsep{40pt}}ll}
\toprule
Action Type & Description\\
\midrule
click [elem] & Click on elem.\\
hover [elem] & Hover on elem.\\
type [elem] [text] & Type text on elem.\\
press [key\_comb] & Press a key combo.\\
new\_tab & Open a new tab.\\
tab\_focus [index] & Focus on the i-th tab.\\
close\_tab & Close current tab.\\
goto [url] & Open url.\\
go\_back & Click back.\\
go\_forward & Click forward.\\
scroll [up\textbar down] & Scroll up or down.\\
stop [answer] & End with an output\\
\bottomrule
\end{tabular}
}
\end{table}

\subsection{System Prompt}
\begin{tcolorbox}[colback=gray!5, colframe=black!30, title=\textbf{System Prompt}, coltitle=black, sharp corners=south, boxrule=0.2pt, breakable, before upper=\raggedright]

You are an autonomous intelligent agent tasked with navigating a web browser. You will be given web-based tasks. These tasks will be accomplished through the use of specific actions you can issue.

Here's the information you'll have:
\begin{itemize}
    \item \textbf{User's objective:} This is the task you're trying to complete.
    \item \textbf{Current URL:} This is the page you're currently navigating.
    \item \textbf{Current screenshot:} A screenshot of the current webpage, with each interactable element assigned a unique numerical id.
    \item \textbf{Current Observation:} Lists the IDs of all interactable elements in the format \texttt{[id] [tagType] [text content]}. \texttt{tagType} is the type of the element, such as button, link, or textbox.
    \item \textbf{Open tabs:} The tabs you have opened.
    \item \textbf{Previous actions:} History of actions that you have performed. It may be helpful to track your progress.
    \item \textbf{Previous screenshots:} \jh{History of previous screenshots leading up to the current state by previous actions history. It may be helpful to track your progress.}
    \item \textbf{Meta-plan:} A structured high-level guideline outlining the logical sequence of steps you should consistently follow to effectively solve any given task.
\end{itemize}

\textbf{Actions you can perform:}
\begin{itemize}
    \item \textit{Page Operations:} \texttt{click [id]}, \texttt{type [id] [content]}, \texttt{hover [id]}, \texttt{scroll [down]}, etc.
    \item \textit{Tab Management:} \texttt{new\_tab}, \texttt{tab\_focus [index]}, \texttt{close\_tab}
    \item \textit{Navigation:} \texttt{goto [url]}, \texttt{go\_back}, \texttt{go\_forward}
    \item \textit{Completion:} \texttt{stop [answer]}
\end{itemize}

\textbf{Rules to Follow:}
\begin{enumerate}
    \item Only issue valid action from the current observation.
    \item Issue one action at a time.
    \item Follow the examples to reason step by step and then issue the next action.
    \item Based on the meta-plan, explicitly identify your current stage by analyzing previous \jh{history} and the current observation. Then, reason clearly about the immediate next step required to \jh{complete the next unfinished stage in the meta-plan, as part of a coherent plan to ultimately achieve the objective.}
    \item Output action in the form: \texttt{In summary, the next action I will perform is `click [1234]'}.
    \item Use \texttt{stop [answer]} when you think the task is completed.
\end{enumerate}
\end{tcolorbox}
\subsection{Reasoning Example}
\label{appendix:action_gen_few_shot}
\begin{tcolorbox}[colback=gray!5, colframe=black!30, title=\textbf{Reasoning Example}, coltitle=black, sharp corners=south, boxrule=0.2pt, breakable, before upper={\raggedright}]

\textbf{\#\# Inputs} \\

\textbf{Objective:} Help me find the cheapest dark colored guitar.

\textbf{Current URL:} \texttt{http://\_CLASSIFIEDS\_DOMAIN\_}\\
\textbf{Current screenshot:} 
\begin{center}
\includegraphics[width=1.05\linewidth]{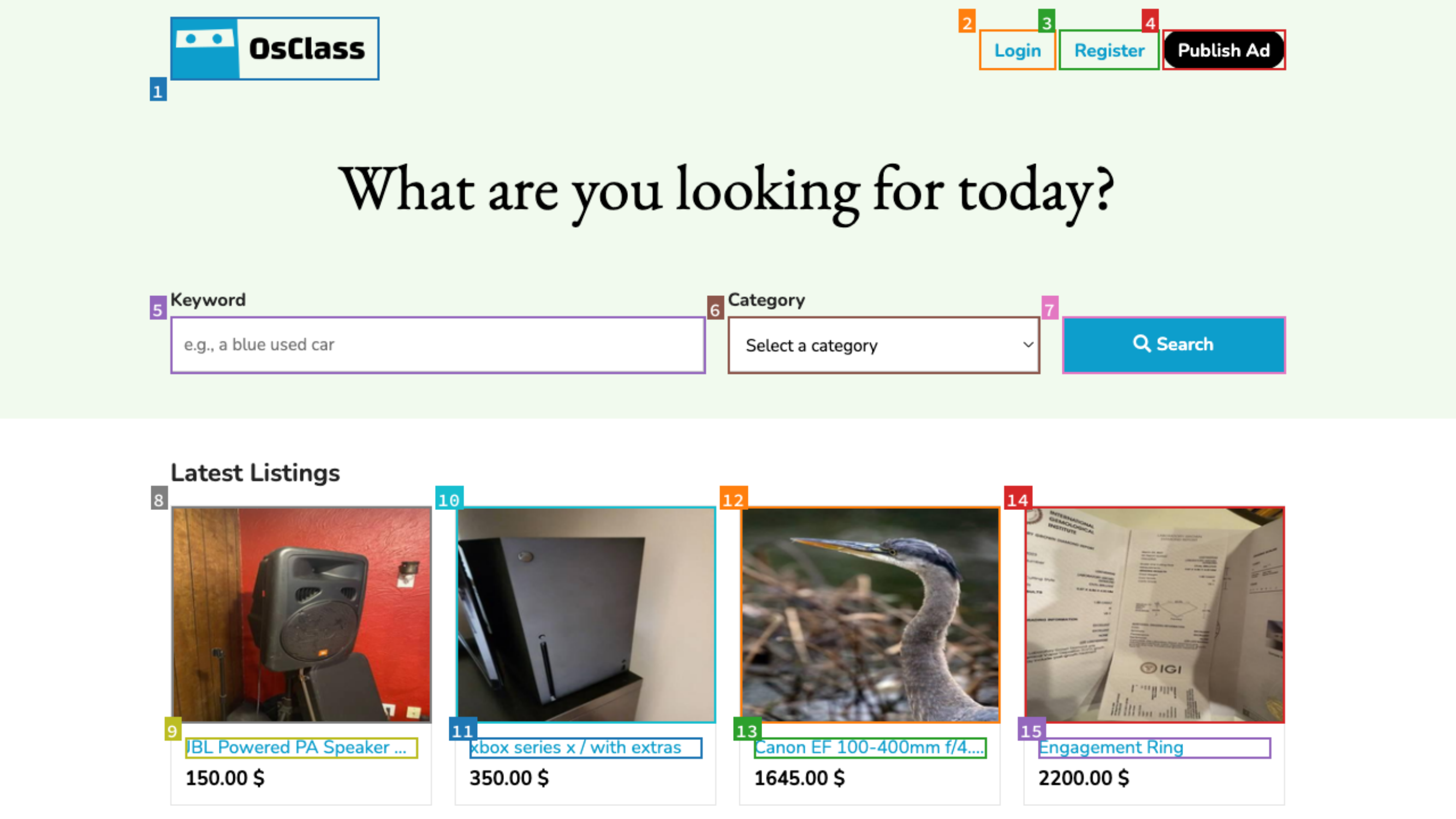}
\end{center}

\textbf{Current Observation:}
\begin{verbatim}
[...]
[5] [INPUT] []
[6] [SELECT] [Select a category]
[7] [BUTTON] [Search]
[9] [A] [JBL Powered PA Speaker]
[11] [A] [xbox series x / with extras]
[...]
\end{verbatim}

\textbf{Open tabs:} [Classifieds]

\textbf{Previous actions:} None

\textbf{Previous screenshots:} None

\textbf{Meta-plan:}
\begin{itemize}
    \item 1. Navigate to classifieds website: Access the classifieds website where musical instruments are sold.
    \item 2. Search for guitar listings: Use the search feature by entering `guitar' to display relevant listings.
    \item 3. \jh{Sort by price: Sort the guitar listings in ascending order of price.}
    \item 4. Filter by Color and Price: Review the sorted guitar listings to identify guitars that are dark-colored and note their prices.
    \item 5. Select Cheapest Guitar: Compare identified dark-colored guitars and choose the listing with the lowest price.
\end{itemize}

\vspace{0.5em}
\rule{\linewidth}{0.3pt} 
\\
\textbf{\#\# Output} \\

\textbf{Reasoning:}
\begin{itemize}
    \item \textit{Step 1 (Task Analysis):} The objective clearly asks for the cheapest dark-colored guitar available on this site.
    \item \textit{Step 2 (\jh{Current Progress Analysis}):} 
    \begin{itemize}
        \item[\textcolor{green}{\ding{51}}] \jh{1. Navigate to classifieds website — The user is already on the homepage of the website.}
        \item[\textcolor{red}{\ding{55}}] \jh{2. Search for guitar listings — This is the next required step.}
    \end{itemize}
    \jh{Given that I have successfully completed the first stage of the meta-plan (i.e., accessing the classifieds website), the next action should be to initiate the keyword search, as outlined in the second stage of the meta-plan.}
    \item \textit{Step 3 (Current Observation Analysis):} I observe a search box (id [5]) which allows searching for specific items.
    \item \textit{Step 4 (Predict next action):} We should type ``guitar" into the search box.
\end{itemize}

\textbf{Action:} \texttt{In summary, the next action I will perform is `type [5] guitar\textbackslash n'}

\end{tcolorbox}

\subsection{Inputs}
\begin{tcolorbox}[colback=gray!5, colframe=black!30, title=\textbf{Inputs}, coltitle=black, sharp corners=south, boxrule=0.2pt, breakable, before upper=\raggedright]

\textbf{Objective:} [\texttt{TASK INSTRUCTION}]

\textbf{Current URL:} [\texttt{CURRENT URL}]

\textbf{Current screenshot:} [\texttt{CURRENT WEBPAGE SCREENSHOT IMAGE}]

\textbf{Current Observation:} [\texttt{CURRENT OBSERVATION}]

\textbf{Open tabs:} [\texttt{OPEN TABS}]

\textbf{Previous actions:} [\texttt{{PREVIOUS ACTIONS}}]

\textbf{\jh{Previous screenshots}:} [\texttt{{PREVIOUS SCREENSHOTS}}]

\textbf{Meta-plan:} [\texttt{{META-PLAN}}]

\end{tcolorbox}
\section{Action \jh{Selection}}
\label{appendix:action_evaluation}
In this section, we provide the full prompt with \ec{the} reasoning example for our proposed action \jh{selection} in Sec.~\ref{sec:method_2_3_action_evaluation}.
\subsection{System Prompt}
\begin{tcolorbox}[colback=gray!5, colframe=black!30, title=\textbf{System Prompt}, coltitle=black, sharp corners=south, boxrule=0.2pt, breakable, before upper=\raggedright]

You are an expert in evaluating the performance of a web navigation agent. The agent is designed to help a human user navigate a website to complete a task.
Given a user's task, a meta-plan to complete the task (i.e., the ideal step-by-step guidelines a successful agent should follow to complete the task), current webpage state, and multiple candidate actions that can be taken at current state, your job is to select the best action that would most effectively help complete the task.

Here's the information you'll have:
\begin{itemize}
    \item \textbf{User's objective:} This is the task you're trying to complete.
    \item \textbf{Current URL:} This is the page you're currently navigating.
    \item \textbf{Current screenshot:} A screenshot of the current webpage, with each interactable element assigned a unique numerical id.
    \item \textbf{Current Observation:} Lists the IDs of all interactable elements in the format \texttt{[id] [tagType] [text content]}. \texttt{tagType} is the type of the element, such as button, link, or textbox.
    \item \textbf{Open tabs:} The tabs you have opened.
    \item \textbf{Previous actions:} History of actions that you have performed. It may be helpful to track your progress.
    \item \textbf{Previous screenshots:} \jh{History of previous screenshots leading up to the current state by previous actions history. It may be helpful to track your progress.}
    \item \textbf{Meta-plan:} A structured high-level guideline outlining the logical sequence of steps you should consistently follow to effectively solve any given task.
    \item \textbf{Target actions:} The set of candidate target actions that can be performed at the current webpage state.
\end{itemize}

\textbf{The types of target actions:}
\begin{itemize}
    \item \textit{Page Operations:} \texttt{click [id]}, \texttt{type [id] [content]}, \texttt{hover [id]}, \texttt{scroll [down]}, etc.
    \item \textit{Tab Management:} \texttt{new\_tab}, \texttt{tab\_focus [index]}, \texttt{close\_tab}
    \item \textit{Navigation:} \texttt{goto [url]}, \texttt{go\_back}, \texttt{go\_forward}
    \item \textit{Completion:} \texttt{stop [answer]}
\end{itemize}

\textbf{Rules to Follow:}
\begin{enumerate}
    \item \jh{Given multiple candidate actions that could be taken at the current state, your job is to compare all the action candidates and select the best one that would most effectively move the user toward completing the task, specifically by considering how far it would move the user forward along the meta-plan (i.e., the ideal trajectory).}
    \item Follow the examples to reason step by step and then select the best action.
    \item \jh{You should provide reasoning that explains why the selected action is better than the other candidates, considering the user's task, the meta-plan, and the history of actions and screenshots.}
\end{enumerate}

\end{tcolorbox}

\subsection{Reasoning Example}
\label{appendix:action_eval_fewshot_examples}
\begin{tcolorbox}[colback=gray!5, colframe=black!30, title=\textbf{Reasoning Example}, coltitle=black, sharp corners=south, boxrule=0.2pt, breakable, before upper=\raggedright]

\textbf{\#\# Inputs} \\

\textbf{Objective:} Buy the least expensive red blanket (in any size) from ``Blankets \& Throws" category.

\textbf{Current URL:} \verb|http://_SHOPPING_DOMAIN_/home_kitchen|\\
\textbf{Current screenshot:} 
\begin{center}
\includegraphics[width=1.05\linewidth]{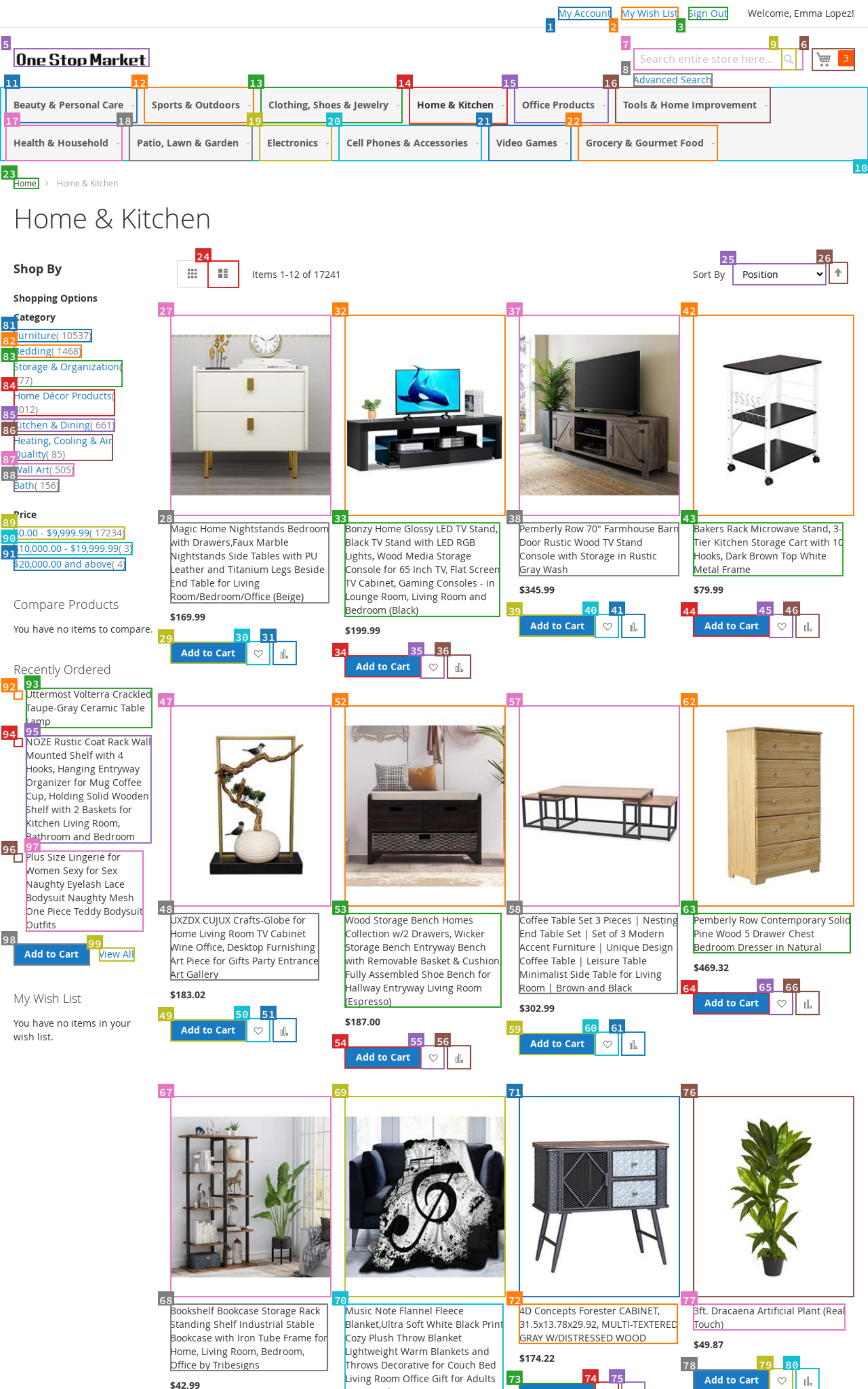}
\end{center}

\textbf{Current Observation:}
\begin{verbatim}
[...]
[7] [INPUT] []
[...]
[82] [A] [Bedding]
[83] [A] [Storage & Organization]
[...]
\end{verbatim}

\textbf{Open tabs:} [Shopping]

\textbf{Previous actions:} None

\textbf{Previous screenshots:} None

\textbf{Meta-plan:}
\begin{itemize}
    \item \jh{1. Navigate to Shopping Website: Open the shopping website where the purchase will be made.}
    \item 2. Access `Blankets \& Throws' Category: Navigate to the `Blankets \& Throws' category from the homepage.
    \item \jh{3. Filter and sort: Apply a filter to show only red blankets (if available) and sort the results by price in ascending order.}
    \item 4. Select Least Expensive Blanket: Choose the least expensive red blanket from the sorted list.
    \item 5. Add to Cart and Purchase: Add the selected blanket to the cart and proceed to complete the purchase by providing necessary payment and shipping information.
\end{itemize}

\textbf{Target actions:}
\begin{itemize}
    \item 1. `\texttt{click [82]}' where [82] is [A] element with content [Bedding]
    \item 2. `\texttt{type [7] [blankets \& throws\textbackslash n]}' where [7] is [INPUT] element with content []
\end{itemize}

\vspace{0.5em}

\rule{\linewidth}{0.3pt} 
\\
\textbf{\#\# Output} \\

\noindent\textbf{Reasoning:}

\begin{itemize}
    \item \textit{Step 1 (Task Analysis):} The user's task is to buy the least expensive red blanket (any size) from the `Blankets \& Throws' category.

    \item \textit{Step 2 (Current Progress Analysis):} 
    \begin{itemize}
        \item[\textcolor{green}{\ding{51}}] 1. Navigate to Shopping Website — The user is already on the homepage.
        \item[\textcolor{red}{\ding{55}}] 2. Access `Blankets \& Throws' Category — This is the next required step.
    \end{itemize}
    The agent must first access the appropriate product category (`Blankets \& Throws') before applying color filters or sorting by price.

    \item \textit{Step 3 (Action Candidate Evaluation):}
    \begin{itemize}
        \item Candidate 1: \texttt{click [82]} — Clicks on `Bedding'
        \begin{itemize}
            \item[\textcolor{green}{\ding{51}}] Most logical next step, as `Blankets \& Throws' would likely be a subcategory within `Bedding'.
            \item[\textcolor{green}{\ding{51}}] Aligns directly with the second step of the meta-plan.
        \end{itemize}

        \item Candidate 2: \texttt{type [7] [blankets \& throws\textbackslash n]}
        \begin{itemize}
            \item[\textcolor{red}{\ding{55}}] Search may result in noisy or incomplete listings, which can interfere with proper filtering and sorting.
            \item[\textcolor{red}{\ding{55}}] May not guarantee a categorized listing specific to `Blankets \& Throws'
        \end{itemize}
    \end{itemize}
\end{itemize}

\vspace{0.8em}
\noindent\textbf{Selected Action:} Since the next upcoming step in the meta-plan is navigating via category links and that `Blankets \& Throws' is likely a subcategory of `Bedding', Candidate 1 is the more reliable and aligned action.
Thus, Candidate 1: `\texttt{click [82]}' is the correct action. \\

\end{tcolorbox}

\subsection{Inputs}
\begin{tcolorbox}[colback=gray!5, colframe=black!30, title=\textbf{Inputs}, coltitle=black, sharp corners=south, boxrule=0.2pt, breakable, before upper=\raggedright]

\textbf{Objective:} [\texttt{TASK INSTRUCTION}]

\textbf{Current URL:} [\texttt{CURRENT URL}]

\textbf{Current screenshot:} [\texttt{CURRENT WEBPAGE SCREENSHOT IMAGE}]

\textbf{Current Observation:} [\texttt{CURRENT OBSERVATION}]

\textbf{Open tabs:} [\texttt{OPEN TABS}]

\textbf{Previous actions:} [\texttt{{PREVIOUS ACTIONS}}]

\textbf{Previous screenshots:} [\texttt{{PREVIOUS SCREENSHOTS}}]

\textbf{Meta-plan:} [\texttt{{META-PLAN}}]

\textbf{Target actions:} [\texttt{{TARGET ACTIONS}}]
\end{tcolorbox}
\subsection{Ablation on Few-shot Reasoning Examples}
\label{appendix:ablation_few_shot_reasoning_examples}
\begin{table}[ht]
\centering
\caption{Ablation on the number of few-shot reasoning examples on Classifieds. Values in parentheses ($\triangle$) denote the improvement over zero-shot.}
    \vspace{-2mm}
    \renewcommand{\arraystretch}{1.0} 
    \setlength{\tabcolsep}{14pt}
    \resizebox{0.6\linewidth}{!}{
    \begin{tabular}{@{\extracolsep{10pt}}lc@{}}
        \toprule
        \# examples & \tbu{SR}\% ($\triangle$) \\
        \midrule
        Zero-shot      & 29.5 (+0.0) \\
        1-shot         & 31.2 (+1.7) \\
        2-shot         & 31.6 (+2.1) \\
        3-shot  & 32.1 (+2.6) \\
        \bottomrule
    \end{tabular}
    }
    \label{tab:ablation_fewshot}
    \vspace{-1mm}
\end{table}
\noindent\ec{To investigate the sensitivity of the few-shot reasoning examples for progress-aware reasoning, we ablate the number of few-shot reasoning examples provided for the action selection.
As shown in Table~\ref{tab:ablation_fewshot}, providing few-shot reasoning examples leads to superior performance compared to the zero-shot setting, indicating that these examples empower the action selector to reliably judge subtask completion (Eq.~\ref{eq:5_completion}), thereby facilitating more robust progress-aware action selection. Furthermore, we observe a marginal yet consistent increase in success rates as the number of examples grows from 1-shot to 3-shot. Given that 3-shot examples yield the best results by providing a sufficiently representative variety of reasoning patterns, we adopt this as our default configuration.}

\subsection{Analysis of Action Candidate Filtering}
\label{appendix:ablation_candidate_filtering}
\cam{To investigate whether feeding only the top-5 frequently generated action candidates to our action selection (Eq.~\ref{eq:7_action_selection_by_value}) discards genuinely distinct actions, we examine the actual diversity of the generated candidates.
Out of $N=20$ candidates, there is an average of 14 exact duplicates (a 70.5\% duplication rate), leaving only about 6 unique actions ($\pm$4.0 std) per time step.
Consequently, taking the top-5 most frequent actions effectively captures the vast majority of the distinct action space.
To further evaluate the impact of including these otherwise discarded candidates in the voting pool, we expand the voting pool to the top-7 and top-10 most frequent action candidates.
Table~\ref{tab:ablation_candidate_filtering} shows the average proportion of unique actions discarded from the final voting pool and the corresponding task success rates, depending on the filtering threshold.
The marginal performance variation remaining within $\pm$1\% demonstrates that our progress-aware voting mechanism is generally robust, successfully identifying actions that lead to task success even when exposed to a larger candidate pool.}
\begin{table}[ht]
\centering
\caption{Ablation on action candidate filtering for action selection (Eq.~\ref{eq:7_action_selection_by_value}) on Classifieds. Values in parentheses ($\triangle$) denote the difference from the default (top-5).}
    \renewcommand{\arraystretch}{1.0}
    \setlength{\tabcolsep}{6pt}
    \resizebox{0.85\linewidth}{!}{
    \begin{tabular}{lcc}
        \toprule
        \makecell[l]{Filtering\\threshold} & \makecell{Discarded unique\\actions \% ($\triangle$)} & SR\% ($\triangle$) \\
        \midrule
        Top-5 & 18.2 (+0.0)     & 32.1 (+0.0) \\
        Top-7           & 9.2 (-9.0)    & 32.5 (+0.4) \\
        Top-10          & 3.1 (-15.1)   & 31.2 (-0.9) \\
        \bottomrule
    \end{tabular}
    }
    \label{tab:ablation_candidate_filtering}
    \vspace{-4mm}
\end{table}

\subsection{Comparison with Frequency-based Action Selection}
\label{appendix:frequency_based_selection}
\cam{In Table~\ref{tab:frequency_based_selection}, we further compare our progress-aware voting with frequency-based selection, which simply chooses the most frequently generated action, under the same action generation budget of $N=20$.
Replacing our voting with frequency-based selection drops the success rate from 32.1\% to 27.8\%, suggesting that LLMs often repeatedly generate plausible but detouring or incorrect actions, which our progress-aware voting filters out by grounding action evaluation in the progress on the meta-plan.}
\begin{table}[ht]
\centering
\caption{Comparison with frequency-based action selection under a fixed action generation budget of $N=20$ on Classifieds.}
    \renewcommand{\arraystretch}{1.0}
    \setlength{\tabcolsep}{14pt}
    \resizebox{0.8\linewidth}{!}{
    \begin{tabular}{lc}
        \toprule
        Action selection & SR\% \\
        \midrule
        Most-frequent & 27.8 \\
        \textbf{Progress-aware voting (Ours)} & \textbf{32.1} \\
        \bottomrule
    \end{tabular}
    }
    \label{tab:frequency_based_selection}
\end{table}
\section{Accuracy of Progress Tracking}
\label{appendix:progress_tracking_accuracy}
\cam{In Table~\ref{tab:progress_tracking_accuracy}, we evaluate how reliably MAPLE estimates subtask-level progress by manually annotating its trajectories on 35 Classifieds tasks sampled across all difficulty levels.
At each time step $t$, we compare the model's progress estimation against human annotations using two accuracy metrics: subtask completion accuracy ($\text{Acc}_{\text{comp}}$) measuring the element-wise accuracy of predicting the completion status $\bm{c}_t$ (Eq.~\ref{eq:5_completion}), and next subtask accuracy ($\text{Acc}_{\text{next}}$) measuring the accuracy of identifying the next incomplete subtask $h_{k^{\star}}$.
For each metric, we report the average accuracy over all evaluated estimations.
The high accuracy across all difficulty levels demonstrates that MAPLE can reliably track subtask-level progress, even for long-horizon tasks.}
\begin{table}[ht]
\centering
\caption{Accuracy of progress tracking on Classifieds, measured against human annotations at each time step.
}
    \renewcommand{\arraystretch}{1.0}
    \setlength{\tabcolsep}{8pt}
    \resizebox{0.95\linewidth}{!}{
    \begin{tabular}{lcccc}
        \toprule
        \multirow{2}{*}{Metric} & \multicolumn{3}{c}{Reasoning difficulty} & \multirow{2}{*}{Overall} \\
        \cmidrule(lr){2-4}
        & Easy & Medium & Hard & \\
        \midrule
        $\text{Acc}_{\text{comp}}$ (\%) & 95.1 & 94.8 & 91.5 & 93.5 \\
        $\text{Acc}_{\text{next}}$ (\%) & 85.2 & 82.9 & 79.5 & 82.2 \\
        \bottomrule
    \end{tabular}
    }
    \label{tab:progress_tracking_accuracy}
\end{table}

\section{Dynamic Replanning of Meta-Plan}
\label{appendix:dynamic_replanning}
To cope with unexpected variations during web navigation, \cv{several studies~\cite{erdogan2025plan,zhang2408webpilot,cheng2025webatlas}} proposed dynamically updating the meta-plan rather than relying on a static one established at the initial state.
\cam{Motivated by these studies, we further investigated the effect of dynamic replanning by updating the meta-plan throughout the trajectory and generating subsequent actions based on the updated meta-plan.}
\cam{For updating the meta-plan, we consider three replanning strategies.
(i) \textit{Remove/Revise}: the meta-plan is updated after every action execution using only the \textbf{Revise} and \textbf{Adjust} operations, which revise or remove parts of the remaining incomplete plan that are no longer executable or essential for completing the task.
(ii) \textit{Surprise-gated}: inspired by WebATLAS~\cite{cheng2025webatlas}, the meta-plan is updated with the same two operations, but only when an LLM judge determines that the actual observation substantially deviates from the expected outcome of the executed action.
(iii) \textit{Enrich}: the meta-plan is updated after every action execution as in (i), with the additional \textbf{Add} and \textbf{Augment} operations, which insert new stages or enrich existing ones based on information discovered mid-trajectory (e.g., element names, filter options).}
Instead of using the static meta-plan \jh{generated from} Appendix~\ref{appendix:meta_plan_generation}, the meta-plan is updated using the prompt below, allowing the policy model to generate actions corresponding to the updated meta-plan:
\begin{tcolorbox}[colback=gray!5, colframe=black!30, title=\textbf{System Prompt}, coltitle=black, sharp corners=south, boxrule=0.2pt, breakable, before upper=\raggedright]

You are an expert web navigation planner. You will be given the following inputs:

\begin{itemize}
    \item \textbf{User's objective:} This is the task you're trying to complete.
    \item \textbf{Current screenshot:} A screenshot of the current webpage, with each interactable element assigned a unique numerical id.
    \item \textbf{Current Observation:} Lists the IDs of all interactable elements in the format \texttt{[id] [tagType] [text content]}. \texttt{tagType} is the type of the element, such as button, link, or textbox.
    \item \textbf{Previous actions:} History of actions that you have performed. It may be helpful to track your progress.
    \item \textbf{Previous screenshots:} \jh{History of previous screenshots leading up to the current state by previous actions history. It may be helpful to track your progress.}
    \item \textbf{Meta-plan:} A structured high-level guideline outlining the logical sequence of steps you should consistently follow to effectively solve any given task.
\end{itemize}

\textbf{Actions you can perform:}
\begin{itemize}
    \item \textit{Page Operations:} \texttt{click [id]}, \texttt{type [id] [content]}, \texttt{hover [id]}, \texttt{scroll [down]}, etc.
    \item \textit{Tab Management:} \texttt{new\_tab}, \texttt{tab\_focus [index]}, \texttt{close\_tab}
    \item \textit{Navigation:} \texttt{goto [url]}, \texttt{go\_back}, \texttt{go\_forward}
    \item \textit{Completion:} \texttt{stop [answer]}
\end{itemize}

\vspace{0.5em}
\textbf{Your job is to do the following:}

\begin{enumerate}
    \item \textbf{Identify the Current Progress Status:} 
    Based on the previous history and the current web page screenshot, identify the last fully completed stage in the meta-plan to assess how far the agent has progressed.
    \item \textbf{Self-Verify the Next Stage} \\
    Evaluate whether the next incomplete stage in the meta-plan satisfies the following conditions based on the current observations:

    \begin{itemize}
        \item \textcolor{green}{\ding{51}} \textbf{Executable}: Can this stage be completed by interacting with the elements currently listed in the observation?
        \item \textcolor{green}{\ding{51}} \textbf{Essential}: Is this stage necessary for achieving the user’s objective?
    \end{itemize}

    If the next stage does not satisfy these conditions:

    \begin{itemize}
        \item \textbf{Revise} the plan by removing or updating the invalid stage.
        \item \textbf{Adjust} the subsequent stages as needed to ensure the meta-plan still leads to successful completion of the user’s objective.
    \end{itemize}
    \cam{You may also apply the following operations to the remaining incomplete stages:}
    
    \begin{itemize}
        \item \textbf{Add}: \cam{Insert a new stage when the current observation reveals a necessary intermediate step that is missing from the plan (e.g., a required login step, a category page that must be opened first, or a prerequisite sorting step).}
        \item \textbf{Augment}: \cam{Enrich the description of any remaining stage with concrete information discovered from the current observation and the trajectory so far (e.g., exact element names or labels, available filter or sort options, discovered URLs, or prerequisite sub-steps), so that the stage becomes more specific and actionable.}
    \end{itemize}

    If the next stage is valid and executable \cam{with no useful information to add}, keep it and all following stages unchanged.
\end{enumerate}

\vspace{0.5em}
\textbf{Output Format:} \\
Format your response as a JSON array of stage objects without additional commentary.\\
Example:
\begin{verbatim}
[
    {
      "stage_name": "Search",
        "description": "Search for the
        target product using
        appropriate keywords"
    },
    {
        "stage_name": "Price Comparison",
        "description": "Compare prices,
        potentially using sorting
        or filtering functionality"
    },
    ...
]
\end{verbatim}
\end{tcolorbox}
\begin{tcolorbox}[colback=gray!5, colframe=black!30, title=\textbf{Inputs}, coltitle=black, sharp corners=south, boxrule=0.2pt, breakable, before upper=\raggedright]
\textbf{Objective:} [\texttt{TASK INSTRUCTION}]

\textbf{Current screenshot:} [\texttt{CURRENT WEBPAGE SCREENSHOT IMAGE}]

\textbf{Current Observation:} [\texttt{CURRENT OBSERVATION}]

\textbf{Previous actions:} [\texttt{{PREVIOUS ACTIONS}}]

\textbf{Previous screenshots:} [\texttt{{PREVIOUS SCREENSHOTS}}]

\textbf{Meta-plan:} [\texttt{{META-PLAN}}]
\end{tcolorbox}
\setlength{\tabcolsep}{5pt} 
\begin{table}[ht]
\centering
\caption{Effect of dynamic replanning strategies of meta-plan on Classifieds, depending on the level of reasoning difficulty. Values in the parentheses ($\triangle$) denote the improvement compared to the \jh{baseline} method~\cite{webdreamer} without the meta-plan-guided action generation and dynamic replanning.}
\label{tab:3_meta_plan_replanning}
{ 
\renewcommand{\arraystretch}{1.28}
\resizebox{1.0\linewidth}{!}{
\begin{tabular}{@{\extracolsep{-3pt}}cc C{1.4cm} C{1.4cm} C{1.4cm} c}
\toprule
\multicolumn{1}{c}{\multirow{2}{*}{\begin{tabular}{@{}c@{}}Action Gen.\\w/ Meta-Plan?\end{tabular}}} & \multicolumn{1}{c}{\multirow{2}{*}{\begin{tabular}{@{}c@{}}Dynamic\\Replanning\end{tabular}}} & \multicolumn{3}{c}{Reasoning difficulty (SR\%) \textuparrow} & \multicolumn{1}{c}{\multirow{2}{*}{\begin{tabular}{@{}c@{}}Classifieds\\SR\% ($\triangle$) \textuparrow\end{tabular}}} \\
\cmidrule(lr){3-5}
&  &  Easy & Medium & Hard & \\
\midrule
\textcolor{red}{\ding{55}} & \textcolor{red}{\ding{55}} & 47.1 & 14.5 & 12.2 & 23.2 (+0.0) \\
\textcolor{green!50!black}{\ding{51}} & \textcolor{red}{\ding{55}} & 55.9 & 22.4 & 16.7 & \textbf{29.9} (+\textbf{6.7})\\
\textcolor{green!50!black}{\ding{51}} & \textit{Remove/Revise} & 55.9 & 21.1 & 14.4 & 28.6 (+5.4)\\
\textcolor{green!50!black}{\ding{51}} & \textit{Surprise-gated} & \textbf{58.8} & 21.1 & 15.6 & \textbf{29.9} (+\textbf{6.7})\\
\textcolor{green!50!black}{\ding{51}} & \textit{Enrich} & 48.5 & \textbf{26.3} & \textbf{18.9} & \textbf{29.9} (+\textbf{6.7})\\
\bottomrule
\end{tabular}
}
}
\vspace{-3mm}
\end{table}
\cam{The results in Table~\ref{tab:3_meta_plan_replanning} show that action generation guided by the static meta-plan consistently exhibits improved performance compared to the \jh{baseline}~\cite{webdreamer}, while further applying \textit{Remove/Revise} replanning leads to a slight performance degradation on medium- and hard-level tasks.
This result possibly suggests that frequently revising or removing parts of the meta-plan can rather lead to suboptimal trajectories in the long-horizon tasks, such as generating incoherent actions that disrupt the continuity of the progress achieved by the previous meta-plan, or skipping essential steps due to premature removal of necessary \cv{subtasks in the previous meta-plan}.}
\cam{In contrast, \textit{Enrich} replanning improves over the static meta-plan on medium- and hard-level tasks but falls behind on easy-level tasks, whereas \textit{Surprise-gated} replanning shows the opposite trend, resulting in the same overall success rate as the static meta-plan.
These results indicate that the effect of dynamic replanning depends on its design, and we leave replanning strategies that are consistently effective across difficulty levels as future work.}
\begin{figure*}[t]
    \centering
    \includegraphics[width=1.0\textwidth]{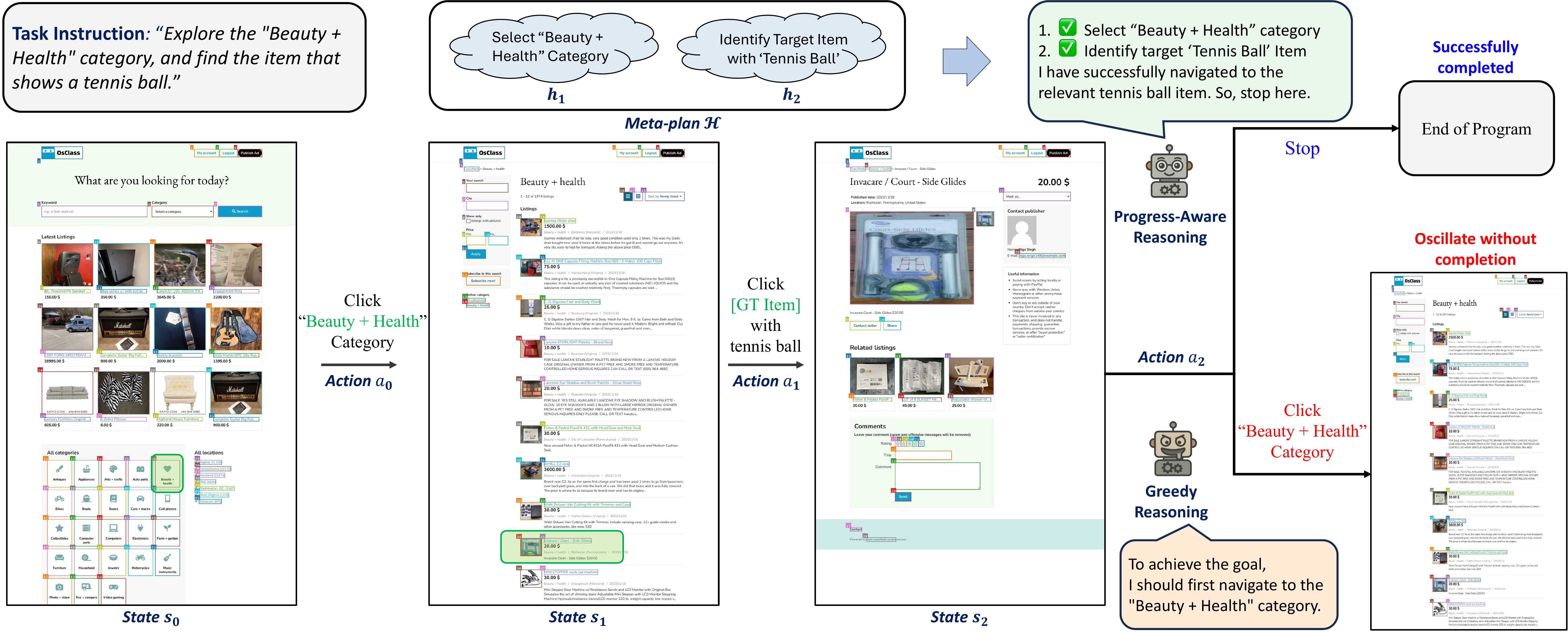}
    \caption{The trajectory of greedy reasoning~\cite{yao2023react, webdreamer, treesearch} (bottom) and progress-aware reasoning (top), where the agent should finalize the item search task.}
\label{fig:action_gen_oscillate}
\end{figure*}

\section{Resource Efficiency}
\ec{In Table~\ref{tab:resource_efficiency}, we further analyze the efficiency of MAPLE in terms of computational resources.
\cam{Note that all the compared methods share the same action generation budget of $N=20$. For action selection, MAPLE uses a fixed budget of $M=20$ evaluations per time step, while WebDreamer and TreeSearch require up to $M=30$ evaluations per action candidate and $M=20$ evaluations per explored state, respectively.}
The results reveal that the baseline frameworks, such as WebDreamer and TreeSearch, induce \cv{heavy API cost, long execution time, and more action steps} due to their additional computational components, including simulation-based rollout~\cite{webdreamer} and backtracking~\cite{treesearch} mechanisms.
Without relying on these computationally heavy routines, our proposed method largely reduces resource overhead while achieving even higher task success rates.
Specifically, MAPLE requires less than half the API cost and latency compared to WebDreamer and TreeSearch, respectively, while achieving a higher success rate.
\cv{Moreover, MAPLE requires fewer action steps to successfully complete the tasks than both baselines, suggesting that its progress-aware action generation and decision process leads to \ec{a more efficient} and direct trajectory toward the goal.}}

\cam{In Table~\ref{tab:matched_budget}, we further compare MAPLE with other baselines, ReAct and Plan-and-Act, under a matched sampling budget.
Following the single-decode setup of ReAct and Plan-and-Act, all methods are evaluated under the action generation budget of $N=1$ without action selection.
Compared to ReAct, MAPLE requires longer execution time but provides a substantial performance boost (+8.6\%).
Compared to Plan-and-Act, MAPLE achieves a significantly higher success rate (+6.4\%) with a slightly shorter execution time.
These results corroborate the efficiency and superiority of our progress-aware action generation under a strictly matched sampling budget.}
\renewcommand{\arraystretch}{1.2}
\setlength{\tabcolsep}{3pt} 
\begin{table}[t]
\centering
\caption{Resource efficiency comparison with WebDreamer and TreeSearch. We report the average of task completion time, API cost (calculated by the number of input and output tokens spent), \cv{number of action steps taken to successfully complete the task}, and task success rate for each framework. \cam{The time and API cost are averaged over all tasks, including both successful and failed trajectories.} \cam{For fair comparison, all the methods are evaluated using GPT-4o under identical token accounting and pricing, with the maximum number of time steps set to 30.}}
\label{tab:resource_efficiency}
\resizebox{1.0\linewidth}{!}{
\begin{tabular}{lcccc}
\toprule
Method & Time (sec)\textdownarrow & API Cost (\$)\textdownarrow & \cv{\# Action Steps\textdownarrow} & Classifieds SR (\%)\textuparrow \\
\midrule
WebDreamer & 665 & 2.61 & \cv{4.6} & 23.2 \\
TreeSearch & 1043 & 1.29 & \cv{14.9} &  29.1 \\
\rowcolor{blue!5}
\textbf{MAPLE} & \textbf{500} & \textbf{1.12} & \cv{\textbf{3.8}} & \textbf{32.1} \\
\bottomrule
\end{tabular}
}
\vspace{-2mm}
\end{table}
\begin{table}[t]
\centering
\caption{Comparison with ReAct and Plan-and-Act under a matched sampling budget of $N=1$ without action selection on Classifieds. We report the average task completion time and success rate. Values in parentheses ($\triangle$) denote the improvement over ReAct.}
    \renewcommand{\arraystretch}{1.2}
    \setlength{\tabcolsep}{8pt}
    \resizebox{0.85\linewidth}{!}{
    \begin{tabular}{lcc}
        \toprule
        Method & Time (sec)\textdownarrow & Classifieds SR\% ($\triangle$)\textuparrow \\
        \midrule
        ReAct & \textbf{127} & 17.9 (+0.0) \\
        Plan-and-Act & 205 & 20.1 (+2.2) \\
        \rowcolor{blue!5}
        \textbf{MAPLE} & 193 & \textbf{26.5} (+\textbf{8.6}) \\
        \bottomrule
    \end{tabular}
    }
    \label{tab:matched_budget}
\vspace{-4mm}
\end{table}

\begin{figure*}[t]
    \centering
    \includegraphics[width=1.0\textwidth]{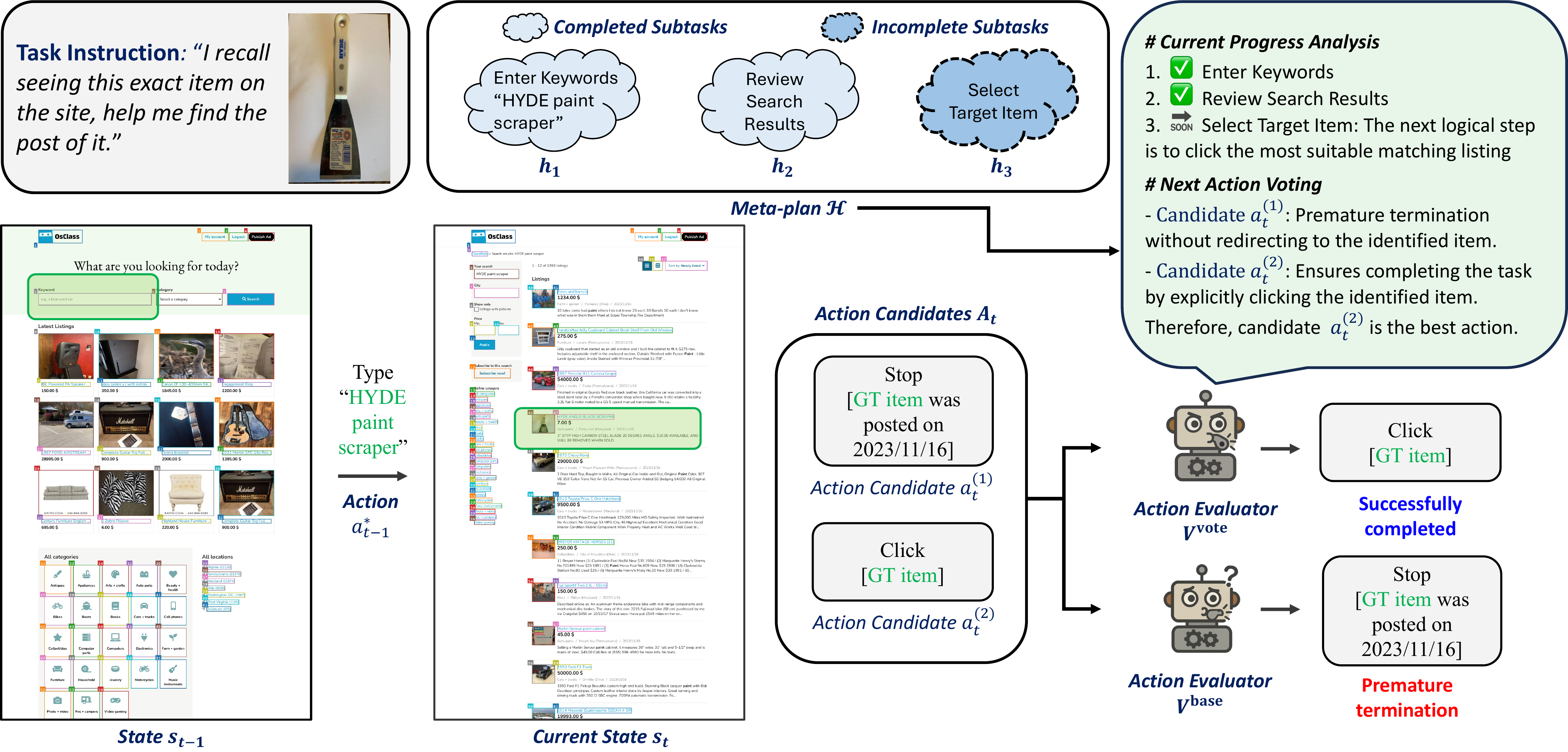}
    \caption{Action selection by conventional value function~\cite{webdreamer, treesearch} (bottom) and our progress-aware action evaluator (top), where the agent should finalize the item search task.}
    \label{fig:action_eval_premature}

    \vspace{7mm}
    \includegraphics[width=1.0\textwidth]{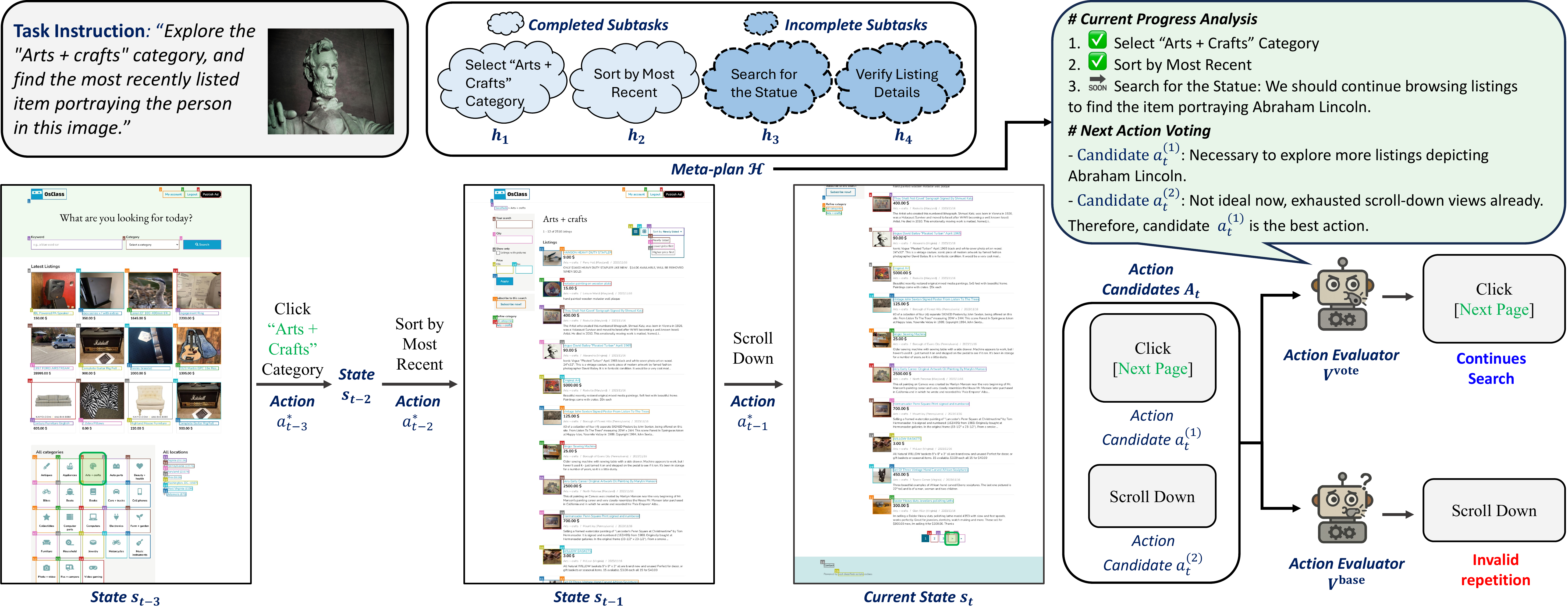}
    \caption{Action selection by conventional value function~\cite{webdreamer, treesearch} (bottom) and our progress-aware action evaluator (top), where agent should continue searching for the target item on the next pages.}
    \label{fig:action_eval_repetition}
\end{figure*}
\section{Qualitative Results}
\label{appendix:qualitative_examples}
\subsection{Action Generation}
In Figure~\ref{fig:action_gen_oscillate}, we visualize the agent's trajectory under greedy reasoning~\cite{webdreamer} and progress-aware reasoning during the action generation process (Sec.~\ref{sec:method_2_2_action_generation}), respectively.
Notably, although the agent has already found the ground truth target item, greedy reasoning oscillates without completing the task. In contrast, our progress-aware reasoning successfully terminates by noticing that the last stage of the meta-plan has already been completed.

\subsection{Action \jh{Selection}}
\label{appendix:action_selection_quali}
In this section, we visualize qualitative examples of the action selection process by the conventional action value function~\cite{webdreamer} and our progress-aware action evaluator.
In Figure~\ref{fig:action_eval_premature}, the conventional value function greedily assigns a higher value to the stopping action, prematurely terminating the task despite the objective (i.e., navigating to the post of the identified item) not being fulfilled.
In contrast, our proposed action evaluation selects the appropriate \texttt{click} action rather than the premature stop action, based on explicitly focusing on the next remaining step of the meta-plan (i.e., clicking the identified item), leading to successful task completion.

Also, in Figure~\ref{fig:action_eval_repetition}, we note that our proposed evaluator also effectively resolves the invalid action repetition issue, where the conventional action evaluator repeatedly selects the scroll down action although the page has already reached to the bottom.
Unlike the conventional evaluator, our proposed action evaluator selects a more effective action (i.e., turning to the next page) that enables further search, deviating from the invalid action loop by focusing on the next remaining subgoal in the meta-plan.

\end{document}